\documentclass[11pt]{article}

\usepackage[preprint]{acl}

\usepackage{times}
\usepackage{latexsym}
\usepackage[T1]{fontenc}
\usepackage[utf8]{inputenc}
\usepackage{microtype}
\usepackage{graphicx}

\usepackage{booktabs}
\usepackage{array}
\usepackage{xcolor}
\usepackage{xspace}
\usepackage{amsmath}
\usepackage{amssymb}
\usepackage{csquotes}
\usepackage{float}

\newcommand{\ours}{\textsc{RadFACETS}\xspace}

\newcommand{\prelim}[1]{#1}
\newcommand{\confirm}[1]{#1}
\newcommand{\mns}{\llap{\scalebox{0.62}[1]{$-$}\kern0.3pt}}

\newcommand{\yes}{\checkmark}
\newcommand{\no}{--}
\newcommand{\partly}{(\checkmark)}

\title{\ours: A Multi-Modality Resource of Physician Ratings of Generated Reports for Validating Report Evaluation Metrics}

\newcommand{\aTUMai}{1}
\newcommand{\aMCML}{2}
\newcommand{\aTUMrad}{3}
\newcommand{\aMSHLS}{4}
\newcommand{\aCAMP}{5}
\newcommand{\aOxford}{6}
\newcommand{\aUW}{7}
\newcommand{\aTUMpath}{8}
\newcommand{\aNanjingUS}{9}
\newcommand{\aCUHK}{10}
\newcommand{\aChifeng}{11}
\newcommand{\aGenevaHUG}{12}
\newcommand{\aGeneva}{13}
\newcommand{\aNCT}{14}
\newcommand{\aDKFZ}{15}
\author{
 \parbox{\textwidth}{\centering
  \textbf{Johannes Moll\textsuperscript{\aTUMai,\aMCML,\aTUMrad}},
  \textbf{Jean-Philippe Corbeil\textsuperscript{\aMSHLS}},
  \textbf{Ruochen Li\textsuperscript{\aMCML,\aCAMP,\aOxford}}, \\
  \textbf{Juampablo E. Heras Rivera\textsuperscript{\aUW}},
  \textbf{Jingsong Liu\textsuperscript{\aMCML,\aTUMpath}},
  \textbf{Tristan Lemke\textsuperscript{\aTUMrad}},
  \textbf{Lea Schumann\textsuperscript{\aTUMrad}}, \\
  \textbf{Lena Schmitzer\textsuperscript{\aTUMrad}},
  \textbf{Jannik Kahmann\textsuperscript{\aTUMrad}},
  \textbf{Era Stambollxhiu\textsuperscript{\aTUMrad}},
  \textbf{Celine Dürner\textsuperscript{\aTUMrad}}, \\
  \textbf{Yidan Zhang\textsuperscript{\aNanjingUS}},
  \textbf{Baojie Wen\textsuperscript{\aNanjingUS}},
  \textbf{Catherine Po Ling Chan\textsuperscript{\aCUHK}},
  \textbf{Sara Haseli\textsuperscript{\aUW}}, \\
  \textbf{Joe O'Sullivan\textsuperscript{\aUW}},
  \textbf{Thaddeus Wright\textsuperscript{\aUW}},
  \textbf{Napas Tiras\textsuperscript{\aUW}},
  \textbf{Jiale Yu\textsuperscript{\aChifeng}},
  \textbf{Ayako Ura\textsuperscript{\aTUMpath}}, \\
  \textbf{Abiram Sandralegar\textsuperscript{\aGenevaHUG}},
  \textbf{Lukas Sveikata\textsuperscript{\aGenevaHUG,\aGeneva}},
  \textbf{Douglas Teodoro\textsuperscript{\aGeneva}},
  \textbf{Han Li\textsuperscript{\aTUMpath}},
  \textbf{Yuan Bi\textsuperscript{\aMCML,\aCAMP}}, \\
  \textbf{Alison Noble\textsuperscript{\aOxford}},
  \textbf{Nassir Navab\textsuperscript{\aMCML,\aCAMP}},
  \textbf{Mehmet Kurt\textsuperscript{\aUW}},
  \textbf{Jalal Andre\textsuperscript{\aUW}},
  \textbf{Daniel Rückert\textsuperscript{\aTUMai,\aMCML}}, \\
  \textbf{Paul Vozila\textsuperscript{\aMSHLS}},
  \textbf{Asma Ben Abacha\textsuperscript{\aMSHLS,\dag}},
  \textbf{Lisa C. Adams\textsuperscript{\aTUMrad,\dag}},
  \textbf{Keno K. Bressem\textsuperscript{\aTUMrad,\aNCT,\aDKFZ,\dag}}
 }
\\
\\
 \parbox{\textwidth}{\footnotesize\leftskip=0pt plus .5fil\rightskip=0pt plus -.5fil\parfillskip=0pt plus 1fil
  \textsuperscript{\aTUMai}AI in Healthcare and Medicine, Technical University of Munich (TUM) and TUM University Hospital, Munich, Germany \quad
  \textsuperscript{\aMCML}Munich Center for Machine Learning (MCML), Munich, Germany \quad
  \textsuperscript{\aTUMrad}Department of Diagnostic and Interventional Radiology, Klinikum rechts der Isar, TUM University Hospital, Munich, Germany \quad
  \textsuperscript{\aMSHLS}Microsoft Healthcare \& Life Sciences \quad
  \textsuperscript{\aCAMP}Computer Aided Medical Procedures (CAMP), Technical University of Munich, Munich, Germany \quad
  \textsuperscript{\aOxford}Institute of Biomedical Engineering, University of Oxford, UK \quad
  \textsuperscript{\aUW}University of Washington, Seattle, USA \quad
  \textsuperscript{\aTUMpath}Institute of Pathology, Technical University of Munich, TUM School of Medicine and Health, Munich, Germany \quad
  \textsuperscript{\aNanjingUS}Department of Ultrasound, Nanjing Drum Tower Hospital, Nanjing University, Nanjing, China \quad
  \textsuperscript{\aCUHK}Department of Otorhinolaryngology, The Chinese University of Hong Kong, Hong Kong SAR, China \quad
  \textsuperscript{\aChifeng}Affiliated Hospital of Chifeng University, Chifeng, China \quad
  \textsuperscript{\aGenevaHUG}Geneva University Hospitals, Geneva, Switzerland \quad
  \textsuperscript{\aGeneva}University of Geneva, Geneva, Switzerland \quad
  \textsuperscript{\aNCT}National Center for Tumor Diseases West, Essen, Germany \quad
  \textsuperscript{\aDKFZ}Medical Data Science in Oncology, German Cancer Research Center, Heidelberg, Germany \\
  \textsuperscript{\dag}Equal senior authorship \quad
  \textbf{Correspondence:} johannes.moll@tum.de}
}

\begin{document}
\maketitle

\begin{abstract}
Report generation now extends beyond chest X-ray to CT, MRI, ultrasound and histopathology.
However, the automatic metrics used to evaluate these reports were mostly designed, trained and validated on chest X-ray reports, and their validity for other modalities is largely untested.
No public expert-annotated set rates both the overall quality and individual aspects of system outputs from several modalities and body regions with one rubric.
We present \ours, a resource for developing and validating report evaluation metrics with \prelim{1,802} reference--candidate report pairs from \prelim{1,301} studies.
Its seven subsets cover chest X-ray, chest CT, head CT, brain MRI, brain tumor MRI, ultrasound of the breast, thyroid and liver, and histopathology of endometrial carcinoma.
The candidates are outputs of 24 report generation systems, supplemented in two subsets by candidates constructed from report text.
Sixteen physicians rate the candidates against their references for overall quality, completeness, correctness, agreement on the main diagnosis, safety risk and presentation.
Inter-physician agreement on overall quality ranges from \prelim{0.48} to 0.93 in Spearman's $\rho$ across subsets.
We evaluate 17 metrics within each subset, with inter-physician agreement as the benchmark for metric--physician agreement.
Pooled over the five subsets with 200 pairs, none of the 13 metrics evaluated in all of them matches inter-physician agreement, and the best falls short by 0.11.
The leading metrics differ between subsets.
We release the candidate reports, physician ratings and per-case metric scores of six subsets, divided into development and test data.\footnote{\url{https://github.com/jomoll/RADFACETS}}
\end{abstract}

\section{Introduction}
\label{sec:intro}

Automated report generation, in which a model drafts the report for a medical imaging study, was long studied mainly on chest X-rays, where a study consists of one or two two-dimensional images \citep[e.g.,][]{jing2018automatic,chen2020r2gen,Bannur2024MAIRA2GR,chen2024chexagent}.
Models have since become capable of generating reports from volumetric studies in chest and brain CT \citep{hamamci2026ctrate,li2025braingpt} and brain MRI \citep{kondepudi2025neurovfm,sun2026perfact, herasrivera2026btreport}, from multi-image ultrasound examinations \citep{she2026echovlm,kang2026sonoreasoner} and from gigapixel whole-slide histopathology images \citep{ding2025titan,wang2026qcagent}.

These systems are compared, ranked on leaderboards \citep{zhang2025rexrank} and optimized during training \citep{delbrouck2022semantic,zhang2025editgrpo} with automatic metrics that score a generated report against a reference written by a clinician.
Many metrics in common use were developed on chest X-ray corpora such as MIMIC-CXR and CheXpert Plus \citep{johnson2019mimic,chambon2024chexpertplus}.
Some of them use fixed label sets of chest findings \citep{smit2020chexbert,delbrouck2025srrbert}, others have components trained on chest X-ray reports \citep{jain2021radgraph,ostmeier2024green}, and their agreement with experts has been established mainly on expert-annotated sets of chest X-ray reports such as ReXVal \citep{PhysioNet-rexval-dataset-1.0.0} and RadPref \citep{baharoon2026crimson}.
Whether they remain valid for other modalities and body regions is largely open.

Other metrics were developed on reports of one other modality \citep{hamamci2025crg,yuan2026ctfinebench,acosta2025headctone,kim2025hare} or target several modalities at once \citep{zhao2024ratescore,buess2026polar,corbiere2026radmatch,wang2026atomimed}.
As expert-annotated sets are few outside chest X-ray, the latter have been validated against LLM-generated targets \citep{buess2026polar}, LLM rewrites of the reference \citep{corbiere2026radmatch}, reports of other patients \citep{zhao2024ratescore} or a few studies per modality \citep{wang2026atomimed}.

\begin{table*}[t]
  \centering
  \fontsize{6.8}{7.5}\selectfont
  \setlength{\tabcolsep}{1.3pt}
  \renewcommand{\arraystretch}{1}
  \setlength{\aboverulesep}{1.5pt}
  \setlength{\belowrulesep}{2pt}
  \begin{tabular*}{\textwidth}{@{\extracolsep{\fill}}lccccccrrrccccccl@{}}
    \toprule
     & \multicolumn{5}{c}{\textbf{Modality}} & & & & & & \multicolumn{5}{c}{\textbf{Expert judgments}} & \\
    \cmidrule(lr){2-6}\cmidrule(lr){12-16}
    \textbf{Set} & \textbf{X-ray} & \textbf{CT} & \textbf{MRI} & \textbf{US} & \textbf{Path.} & \textbf{Regions} & \textbf{Systems} & \textbf{Studies} & \textbf{Reports} & \textbf{Readers} & \textbf{Errors} & \textbf{Overall} & \textbf{Compl.} & \textbf{Corr.} & \textbf{Diag.} & \textbf{Public} \\
    \midrule
    ReXVal \citep{PhysioNet-rexval-dataset-1.0.0} & \yes & & & & & 1 & \no & 50 & 200 & 6 (6) & \yes & & & & & yes \\
    RadEvalX \citep{calamida2023radevalx} & \yes & & & & & 1 & 1 & 100 & 100 & 2 (2) & \yes & & & & & yes \\
    RadEval expert set \citep{xu2025radeval} & \yes & & & & & 1 & 3 & 208 & 624 & n/s (1) & \yes & & & & & yes \\
    RadPref \citep{baharoon2026crimson} & \yes & & & & & 1 & 1 & 100 & 200 & 3 (3) & \yes & \yes & & & & yes \\
    ReEvalMed \citep{li2025reevalmed} & \yes & & & & & 1 & \no & 70 & 420 & 2 (1) & \yes & & & & & yes \\
    ReXamine-Global \citep{banerjee2025rexamine} & \yes & & & & & 1 & \no & 240 & 240 & 2 (1) & \yes & & & & & no \\
    \midrule
    RaTE-Eval \citep{zhao2024ratescore} & \yes & \yes & \yes & \yes & & 22 & \no & 426 & 1,856 & 2 (2) & \yes & \yes & & & & yes \\
    CTest-Metric \citep{sharma2026ctest} & & \yes & & & & 1 & 7 & $\leq$175 & 175 & 2 (1--2) & & \yes & & & & no \\
    CT-FineBench \citep{yuan2026ctfinebench} & & \yes & & & & 2 & 2 & 200 & 200 & 2 (2) & & \yes & & & & no \\
    MetricEval-BodyCT \citep{corbiere2026radmatch} & & \yes & & & & 2 & \no & 100 & 300 & 4 (2) & \yes & \partly & & & & yes \\
    HeadCT-ONE \citep{acosta2025headctone} & & \yes & & & & 1 & \no & $\leq$440 & n/s & 1 (1) & \partly & & & & & no \\
    HARE \citep{kim2025hare} & & & & & \yes & n/s & 2 & 75 & 600 & n/s (1) & & \yes & & & & yes \\
    AtomiMed \citep{wang2026atomimed} & \yes & \yes & \yes & \yes & & 6 & 10 & 80 & 800 & 1 (1) & & \partly & & & & no \\
    ClinFusion \citep{yuan2026clinfusion} & \yes & \yes & & & & 2 & 4 & 300 & 1,200 & 6 (6) & & \partly & \partly & \partly & & no \\
    \midrule
    \ours (ours) & \yes & \yes & \yes & \yes & \yes & 6 & 24 & \prelim{1,301} & \prelim{1,802} & 16 (1--2) & & \yes & \yes & \yes & \yes & yes\textsuperscript{\dag} \\
    \bottomrule
  \end{tabular*}
  \caption{Expert-annotated sets for validating report metrics. Chest X-ray sets (top) are a selection, and the list for other modalities (middle) is complete to our knowledge. \emph{Regions} counts body regions, \emph{Systems} the systems whose outputs are rated (\no{} for other candidates), and \emph{Readers} the experts in total (and per report). \emph{Errors} marks errors annotated by type (\partly{} if only the presence of a significant error is judged). Elsewhere, \yes{} marks a rating (yes/no for the diagnosis) and \partly{} a ranking or preference. US, ultrasound. Path., histopathology. Compl., completeness. Corr., correctness. Diag., main diagnosis. n/s, not stated. \textsuperscript{\dag}Brain tumor MRI under a data use agreement.}
  \label{tab:gap}
\end{table*}

The existing sets also differ in what the experts record (Table~\ref{tab:gap}).
Most chest X-ray sets count errors by type, and metrics are validated against the summed count \citep{yu2023radcliq}.
Sets for other modalities usually record an overall score, a ranking or a preference.
These judgments are not interchangeable, as a metric can agree with expert error counts and not with expert overall scores.
Conversely, judges that agree with experts overall still miscount omissions \citep{bologna2026vert}, so an overall judgment cannot validate the sub-scores that many metrics return.
No public set rates both the overall quality and individual aspects of system outputs from several modalities and body regions with one rubric.

\begin{figure}[!t]
  \centering
  \includegraphics[width=\linewidth]{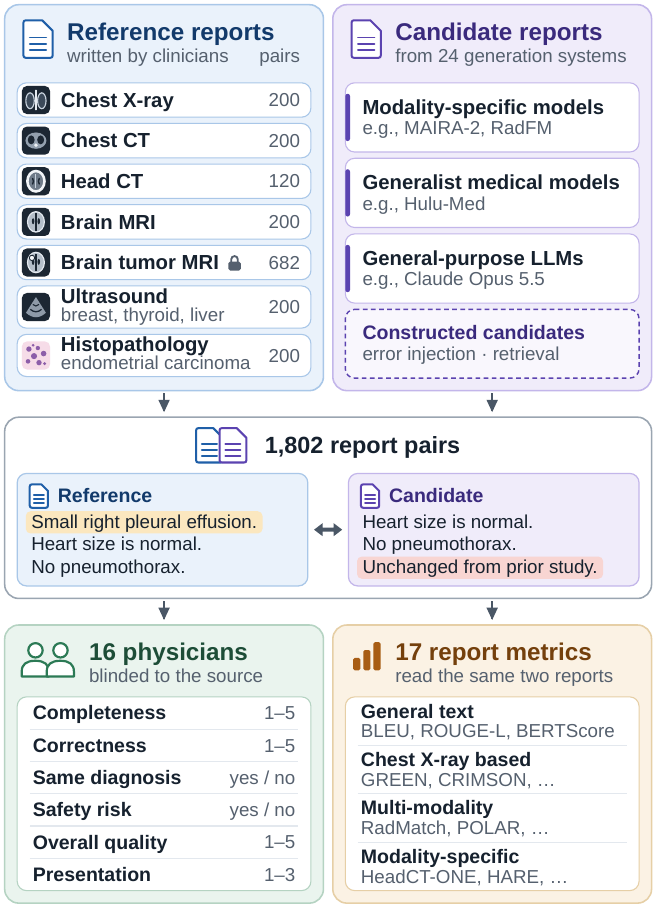}
  \caption{Overview of \ours. Clinical reference reports are paired with candidate reports, which physicians rate and metrics score. The lock marks the subset that requires a data use agreement, and the highlighted sentences of the illustrative example have no counterpart in the other report.}
  \label{fig:schema}
  \vspace{-0.2in}
\end{figure}

We introduce \ours, a resource in which physicians rate system outputs from five modalities and six body regions with one rubric (Figure~\ref{fig:schema}).
It contains \prelim{1,802} pairs of a clinical reference report and a candidate report from \prelim{1,301} studies in seven subsets, namely chest X-ray, chest CT, head CT, brain MRI, brain tumor MRI, ultrasound of the breast, thyroid and liver, and histopathology of endometrial carcinoma.
The candidates are outputs of 24 report generation systems, supplemented in two subsets by candidates constructed from report text.
Physicians who are blinded to the candidate source (\emph{readers}) rate each candidate against its reference for overall quality, completeness, correctness, agreement on the main diagnosis, safety risk and presentation.
A part of every subset is rated by two readers.
The ratings are reference-based by design, as the readers are given the same two inputs as the metrics, and thus measure fidelity to the reference, not diagnostic accuracy against the images.

Alongside the resource, we report the agreement between physicians for every question.
We then use \ours to examine 17 metrics, including those built on chest X-ray reports and those proposed for other modalities.
We test whether a metric agrees with a physician as well as a second physician does, whether the standing of a metric in one subset carries over to the others, and whether metrics and their sub-scores follow the aspect they target.
Pooled over the five subsets with 200 pairs, none of the 13 metrics evaluated in all of them matches inter-physician agreement, and the best falls short by 0.11 in Spearman's $\rho$.
The leading metrics differ between subsets, and only RadFact is among them in all six publicly released subsets.
Sub-scores that target one aspect, such as completeness or correctness, rarely correlate more strongly with the physician ratings of that aspect than the main score of their metric.

\section{Related Work}
\label{sec:related}

\subsection{Expert-Annotated Sets}

\paragraph{Chest X-ray.}
The chest X-ray sets in Table~\ref{tab:gap} annotate errors by type, and only RadPref adds an overall rating.
The candidates in these sets are reports retrieved from other patients, outputs of one to three systems, or LLM rewrites of the reference.

\paragraph{Other modalities.}
RaTE-Eval spans nine modalities but rates sentences and findings paragraphs retrieved from reports of other patients, so no system output is rated, and part of the data is used to fit the metric proposed with it.
MetricEval-BodyCT provides error-by-error annotations and a ranking for LLM-edited chest and abdominal CT reports, and the head CT set of \citet{acosta2025headctone}, which judges LLM-edited reports, is not public.
System outputs of one modality are rated in CTest-Metric and CT-FineBench for CT and by \citet{kim2025hare} for histopathology.
System outputs of several modalities are rated in AtomiMed (pairwise preferences for 20 studies in each of four modalities) and in ClinFusion, which ranks chest X-ray and CT reports against the images.

Among the sets in Table~\ref{tab:gap}, \ours is the only one in which system outputs from several modalities receive ratings rather than rankings or preferences, and the only one that rates completeness, correctness and the main diagnosis in addition to overall quality.
It covers 24 systems, compared with at most ten in the other sets, and the largest number of studies.
\ours does not annotate individual errors and thus complements the error-level annotation of MetricEval-BodyCT.

\begin{table*}[t]
  \centering
  \small
  \setlength{\tabcolsep}{4pt}
  \begin{tabular}{@{}ll>{\raggedright\arraybackslash}p{4.85cm}lrr@{}}
    \toprule
    \textbf{Subset} & \textbf{Reference source} & \textbf{Candidate sources} & \textbf{Readers} & \textbf{Pairs} & \textbf{Normal} \\
    \midrule
    Chest X-ray (XR) & ReXGradient-160K & CXRMate-2, CheXagent-2, MAIRA-2, LLaVA-Rad, UniRG-CXR & residents & 200 & 15\% \\
    Chest CT (CT) & CT-RATE & Dia-LLaMA, Reg2RG, M3D, RadFM, AdaRAG-CT & residents & 200 & 11\% \\
    Head CT (HCT) & CTRG-Brain-263K & Neuro-VL, Claude Opus 5.5, NeuroVFM, MedGemma~1.5; \emph{injected} & neurologist, resident & 120 & 0\% \\
    Brain MRI (MRI) & MR-RATE & Hulu-Med, NeuroVFM, Claude Opus 5.5; \emph{injected}, \emph{retrieved} & residents & 200 & 15\% \\
    Brain tumor MRI (BT) & CoRe-BT & NeuroVFM, Neuro-VL, BTReport, MedPrimitives & neuroradiologists & \prelim{682} & 0\% \\
    Ultrasound (US)\textsuperscript{\ddag} & \citet{li2024ultrasound} & EchoVLM, SonoReasoner, Qwen3-VL, Hulu-Med, GPT-6 Astra & radiologists & 200 & 34\% \\
    Histopathology (Path.) & TCGA-UCEC & PRISM2, WSI-LLaVA, ANTONI-Alpha & pathologists & 200 & 0\% \\
    \bottomrule
  \end{tabular}
  \caption{Subsets of \ours. \emph{Pairs} equals the number of studies except in brain tumor MRI, which has \prelim{up to four candidates for each of 181 studies} and four readers instead of two. \emph{Normal} is the share of reference reports without an abnormal finding. Italic sources are constructed (Section~\ref{sec:constructed}). \textsuperscript{\ddag}67 breast, 66 thyroid and 67 liver pairs.}
  \label{tab:arms}
\end{table*}

\subsection{Metrics and Their Validity Across Modalities}

Report metrics compare the wording of two reports \citep{papineni2002bleu,lin2004rouge,zhang2020bertscore} or content extracted from them, such as pathology labels \citep{smit2020chexbert,delbrouck2025srrbert} and entities and relations \citep{jain2021radgraph,delbrouck2024radgraphxl,zhao2024ratescore}, and RadCliQ combines several such signals in a regression fitted to expert error counts \citep{yu2023radcliq}.
LLM-based judges enumerate the discrepancies between two reports \citep{ostmeier2024green,Bannur2024MAIRA2GR,huang2024fineradscore,jiang2025clear,baharoon2026crimson,corbiere2026radmatch}, encoder models trained on their outputs score reports faster \citep{cho2025crepe,buess2026polar}, and many metrics also return sub-scores such as precision and recall over findings.

In other text generation tasks, the validity of a metric does not carry over between domains, as fine-tuned translation metrics degrade more in an unseen biomedical domain than metrics without such training \citep{zouhar2024finetuned}, and the agreement of LLM judges with humans varies between datasets \citep{bavaresco2025judgebench}.

Direct evidence on how report metrics behave across modalities is limited.
An entity extractor trained only on chest X-ray reports is less accurate than one trained on four modality--anatomy pairs when the test set includes CT and MRI reports \citep{delbrouck2024radgraphxl}.
In the AtomiMed evaluation, the agreement of GREEN with expert preferences is lower for CT, MRI and ultrasound than for X-ray \citep{wang2026atomimed}, whereas a subgroup analysis of RaTE-Eval finds the highest metric--expert correlation for CT reports \citep{bologna2026vert}.
Results for the same metric also diverge between sets, as three studies that differ in candidates, labels and readers report correlations of GREEN with experts on CT reports of 0.70, 0.09 and 0.16 \citep{sharma2026ctest,yuan2026ctfinebench,corbiere2026radmatch}.
Because such values depend on the set and have no fixed scale, we compare metrics only within a subset and measure them against a second physician (Section~\ref{sec:protocol}, \citealp{calderon2025alttest}).

\section{The Resource}
\label{sec:resource}

\subsection{Design}

Each report pair in \ours combines a clinical reference report with a candidate report for the same study.
A \emph{subset} is defined by its source dataset, candidate systems and readers and covers one modality and one or several body regions.
Most subsets have five candidate sources with equal numbers of pairs, assigned as described in Appendix~\ref{app:arms}.
In six subsets every reference is paired with exactly one candidate, so that no two pairs of a subset share a study.
The brain tumor MRI subset pairs each reference with the candidates of up to four sources, which allows testing whether a metric orders them as the readers do (Appendix~\ref{app:bt}).

Reference reports consist of the findings and impression sections as provided by the source datasets.
Brain tumor MRI uses only the findings, and ultrasound and histopathology reports are not divided into these sections.

\subsection{Subsets and Candidate Systems}
\label{sec:arms}

Table~\ref{tab:arms} summarizes the subsets, and Appendix~\ref{app:arms} gives their sampling and further details.
Candidates are outputs of report generation systems, either released by their authors or produced by running the model on the study images, and their text is kept as the systems produced it.

\paragraph{Chest X-ray.}
References come from the public test split of ReXGradient-160K \citep{zhang2025rexgradient}, and candidates are outputs of CXRMate-2 \citep{nicolson2026cxrmate}, CheXagent-2 \citep{chen2024chexagent}, MAIRA-2 \citep{Bannur2024MAIRA2GR}, LLaVA-Rad \citep{zambrano2025chexprompt} and UniRG-CXR \citep{liu2026scaling}.

\paragraph{Chest CT.}
References come from the validation split of CT-RATE \citep{hamamci2026ctrate}, and candidates are released outputs of Dia-LLaMA \citep{chen2025dia}, Reg2RG \citep{chen2025large}, M3D \citep{bai2024m3d}, RadFM \citep{wu2023radfm} and AdaRAG-CT \citep{liang2026beyond}.

\paragraph{Head CT.}
References are 120 CTRG-Brain-263K studies \citep{tang2024work} from NeuroBench, the benchmark released with Neuro-VL \citep{zhao2026frontier}, and candidates are outputs of Neuro-VL, Claude Opus 5.5, NeuroVFM \citep{kondepudi2025neurovfm} and MedGemma~1.5 \citep{sellergren2025medgemma}, and one constructed source (Section~\ref{sec:constructed}).

\paragraph{Brain MRI.}
References come from MR-RATE \citep{forithmus2026mrrate}, and candidates are outputs of Hulu-Med \citep{jiang2025hulumed}, NeuroVFM and Claude Opus 5.5, and two constructed sources.

\paragraph{Brain tumor MRI.}
References are the findings of radiology reports of \prelim{181} MRI studies of glioma patients from CoRe-BT \citep{herasrivera2026corebt}, each paired with the candidates of up to four sources, NeuroVFM, Neuro-VL, BTReport \citep{herasrivera2026btreport} and MedPrimitives, an unpublished system described in Appendix~\ref{app:arms}.
\prelim{Annotation of this subset is ongoing, and this version reports the ratings collected by December 21, 2026.}

\paragraph{Ultrasound.}
References come from the part of a public dataset of breast, thyroid and liver examinations \citep{li2022self,li2024ultrasound} that is included in U2-Bench \citep{le2026u2}.
The reports were written in Chinese, and the subset uses English translations that ultrasound physicians checked against the originals and revised against the images (Appendix~\ref{app:arms}).
Candidates are outputs of EchoVLM \citep{she2026echovlm}, SonoReasoner \citep{kang2026sonoreasoner}, Qwen3-VL \citep{bai2025qwen3vl}, Hulu-Med and GPT-6 Astra.

\paragraph{Histopathology.}
References are the slide-level pathology reports of uterine corpus endometrial carcinoma from TCGA-UCEC \citep{weinstein2013tcga} that were released with TITAN \citep{ding2025titan}, and candidates are outputs of PRISM2 \citep{vorontsov2026prism2}, WSI-LLaVA \citep{liang2024wsillava} and ANTONI-Alpha \citep{moonemans2025antoni}.

\subsection{Constructed Candidates}
\label{sec:constructed}

In the brain MRI and head CT subsets, the system outputs cover mainly the middle and lower part of the rating scale, so we add candidates built from report text.
\emph{Injected} candidates (both subsets) are the reference report with one to three inserted errors, such as an omitted finding, a flipped negation, a wrong laterality or severity, or a fabricated comparison with a prior study (Appendix~\ref{app:arms}).
\emph{Retrieved} candidates (brain MRI) are reports of other patients that match the reference in clinical indication and technique but differ in findings.

Constructed candidates make up 104 of the \prelim{1,802} pairs and are labeled in the release.
They count as one more candidate source of their subset in all analyses, and Section~\ref{sec:metrics} reports how the results change on system outputs alone.
Because the errors of the injected candidates are known, these candidates also serve as a check on the ratings (Section~\ref{sec:validity}).

\subsection{Rubric}
\label{sec:rubric}

Readers answer six questions for every pair (Figure~\ref{fig:schema}, exact wording in Appendix~\ref{app:rubric}).
Completeness, correctness and overall quality are rated from 1 to 5, presentation from 1 to 3, and agreement on the main diagnosis and the presence of a serious safety risk with yes or no.
Completeness and correctness separate omissions from wrong statements.
For completeness, readers count the abnormal findings of the reference, which include lines, tubes and devices, and leave out routine normal statements.
A finding that appears in the candidate with the wrong side or severity therefore counts as conveyed for completeness but as an error for correctness, whereas a finding absent from the reference affects only correctness.
Whether a missing finding matters clinically enters the safety question and the overall rating.
Presentation is rated separately, and readers are asked to disregard it in the overall rating.

\subsection{Readers and Procedure}
\label{sec:procedure}

Two readers rate each subset (Table~\ref{tab:arms}).
They share 40 pairs, and each of them rates half of the remaining pairs alone, which are 80 pairs per reader and 40 in head CT.
The brain tumor MRI subset has four readers, who form two fixed pairs.
\prelim{The partners rate 67 and 80 report pairs in common, so that 147 pairs from 37 studies are double-rated.}

Readers see the reference and the candidate side by side, without the candidate source or any automatic score, and layout is removed from the candidates so that no system can be recognized by its formatting.
The presentation question thus concerns the clarity, order and conciseness of the text.
To support the comparison of long reports, the interface highlights the sentences of one report that correspond to the sentence a reader points at in the other.
These links are computed in advance by a locally run LLM (GLM-5.3-flash) that serves as a judge in no evaluated metric.

\subsection{Release and Intended Use}
\label{sec:release}

We release the candidate reports with their source, the ratings of every reader and the per-case scores of all evaluated metrics at \url{https://github.com/jomoll/RADFACETS}, together with the definitions of the sampling pools and the records of injected errors.
The public release covers the 1,120 pairs of all subsets except brain tumor MRI, which is available under a data use agreement for CoRe-BT.
Reference reports are included for the ultrasound and histopathology subsets with permission, and for the other subsets we release study identifiers, so that users obtain the references under the access conditions of the source datasets.

The five subsets with 200 pairs are each divided into a development and a test half of 100 pairs, stratified by reader, candidate source and normal or abnormal reference, and each half contains 20 of the 40 double-rated pairs.
The head CT and brain tumor MRI subsets serve only for testing, the first with a combination of modality and body region and the second with a source dataset and patient population that the development data lack.
The initial release contains the development halves.
The test halves and the head CT subset will be added in January 2027.

\ours is intended for validating metrics, overall and per aspect, and its development halves support the selection of prompts, judge models and score aggregation, but the resource is not sized for training a metric.

\section{Quality of the Ratings}
\label{sec:quality}

\subsection{Agreement and Score Distributions}
\label{sec:agreement}

\begin{table}[t]
  \centering
  \small
  \setlength{\tabcolsep}{2.6pt}
  \begin{tabular}{@{}lccccccc@{}}
    \toprule
     & \textbf{XR} & \textbf{CT} & \textbf{HCT} & \textbf{MRI} & \textbf{BT} & \textbf{US} & \textbf{Path.} \\
    \midrule
    \multicolumn{8}{@{}l}{\emph{Spearman's $\rho$}} \\
    Completeness & 0.46 & 0.61 & 0.91 & 0.57 & \prelim{0.45} & 0.55 & 0.54 \\
    Correctness & 0.60 & 0.69 & 0.96 & 0.64 & \prelim{0.49} & 0.84 & 0.72 \\
    Overall & 0.61 & 0.73 & 0.93 & 0.71 & \prelim{0.48} & 0.73 & 0.62 \\
    Presentation & 0.24 & 0.21 & 0.34 & 0.68 & \prelim{0.03} & 0.37 & 0.44 \\
    \midrule
    \multicolumn{8}{@{}l}{\emph{Cohen's $\kappa$}} \\
    Same diagnosis & 0.53 & 0.61 & 0.80 & 0.70 & \prelim{0.48} & 0.50 & 0.35 \\
    Safety & 0.45 & 0.70 & 0.63 & 0.33 & \prelim{0.25} & 0.64 & 0.40 \\
    \midrule
    \multicolumn{8}{@{}l}{\emph{All ratings}} \\
    Mean overall & 3.53 & 2.41 & 2.45 & 2.71 & \prelim{2.53} & 2.63 & 3.23 \\
    Safety risk (\%) & 30 & 50 & 63 & 46 & \prelim{36} & 41 & 49 \\
    \bottomrule
  \end{tabular}
  \caption{Inter-reader agreement on the double-rated pairs of each subset (40, and \prelim{147} in brain tumor MRI, where \prelim{the two pairs of readers share 67 and 80}), and, over all ratings, the mean overall rating and the share that flag a serious safety risk. Abbreviations as in Table~\ref{tab:arms}.}
  \label{tab:agreement}
\end{table}

On the double-rated pairs (Table~\ref{tab:agreement}), agreement on the overall rating ranges from $\rho = 0.61$ to 0.73 in the five subsets other than head CT and brain tumor MRI, and agreement on correctness from 0.60 to 0.84.
It is lowest in brain tumor MRI, at \prelim{0.48} overall and \prelim{0.49} for correctness, and highest in head CT (0.93 overall, 0.88 on system outputs alone), where ratings spread widely, with injected candidates near the top of the scale and MedGemma~1.5 rated 1 in all its ratings.
Agreement on completeness is lower (\prelim{0.45}--0.61, and 0.91 in head CT), and $\kappa$ for the same main diagnosis ranges from 0.35 in histopathology to 0.80 in head CT.
With 40 pairs the estimates are imprecise, as the 95\% interval of $\rho = 0.60$ spans about 0.35 to 0.77, so differences between subsets should not be interpreted.

Agreement on safety risk varies most, from $\kappa = \prelim{0.25}$ for brain tumor MRI to 0.70 for chest CT.
\citet{corbiere2026radmatch} likewise report lower agreement between radiologists for clinically significant errors than for all errors.
Agreement on presentation is low in the chest X-ray, chest CT, head CT and brain tumor MRI subsets (0.24, 0.21, 0.34 and \prelim{0.03}), so we treat analyses of the presentation ratings as exploratory.

Overall ratings cover the full scale in every subset (Appendix~\ref{app:distributions}), and Table~\ref{tab:agreement} gives their mean and the share of ratings that flag a serious safety risk.
The chest CT subset contains few highly rated candidates, as 13\% of its overall ratings are 4 or 5, against 55\% for chest X-ray.

\subsection{Validity Checks}
\label{sec:validity}

\paragraph{Aspect ratings.}
On the double-rated pairs of the five subsets with 200 pairs, the correctness rating of one reader correlates with the overall rating of the other at 0.60 to 0.79, as high as the agreement between the two overall ratings (0.61 to 0.73), and the completeness rating at 0.48 to 0.61.
In head CT and brain tumor MRI all three correlations are equal (about 0.9 and \prelim{0.48 to 0.49}), so the comparison does not show whether the aspect ratings differ from the overall rating there.
Within a reader, the overall rating correlates at 0.84 with correctness and at 0.71 with completeness, averaged over the readers of the five subsets with 200 pairs (Figure~\ref{fig:dimcorr} in Appendix~\ref{app:distributions}).
The overall rating is thus close to a correctness rating, so agreement with the overall rating mainly reflects correctness.

\paragraph{Constructed candidates.}
Readers rate injected candidates near the top of the scale (mean overall rating 4.42 in brain MRI and 4.12 in head CT, against 1.94 and 2.03 for system outputs), and the correctness rating falls with the number of injected errors (Appendix~\ref{app:constructed}).

\section{Metric Evaluation}
\label{sec:metrics}

We ask whether a metric agrees with a reader as well as a second reader does, whether its standing carries over between subsets, and whether metrics and their sub-scores follow the aspect they target.
For each question we check whether the answer depends on the constructed candidates.

\subsection{Metrics}

We include reference-based metrics with a public implementation as of December 1, 2026, and assign each to a group.
\emph{General text metrics} are BLEU \citep{papineni2002bleu}, ROUGE-L \citep{lin2004rouge} and BERTScore \citep{zhang2020bertscore}.
\emph{Metrics built on chest X-ray reports} are CheXbert F1 \citep{smit2020chexbert}, RadGraph F1 with the original extractor \citep{jain2021radgraph}, SRR-BERT \citep{delbrouck2025srrbert}, RadCliQ-v1 \citep{yu2023radcliq}, GREEN with the released RadLlama2-7b judge \citep{ostmeier2024green}, CRIMSON \citep{baharoon2026crimson} and RadFact \citep{Bannur2024MAIRA2GR}.
\emph{Multi-modality metrics} are RaTEScore \citep{zhao2024ratescore}, RadGraph F1 with the RadGraph-XL extractor \citep{delbrouck2024radgraphxl}, POLAR \citep{buess2026polar} and RadMatch \citep{corbiere2026radmatch}.
\emph{Modality-specific metrics} are developed on reports of one other modality and scored only in the matching subset.
They are CT-FineBench \citep{yuan2026ctfinebench} in the chest CT subset, HeadCT-ONE \citep{acosta2025headctone} in the head CT subset and HARE \citep{kim2025hare} in the histopathology subset.
CRG \citep{hamamci2025crg}, AtomiMed \citep{wang2026atomimed} and VERT \citep{bologna2026vert} are not included for lack of a public implementation.

Each metric is run with its released implementation, and Table~\ref{tab:metricconfig} in Appendix~\ref{app:metrics} lists the model or judge of every metric.

\subsection{Protocol}
\label{sec:protocol}

\paragraph{Comparison with a second reader.}
On the double-rated pairs of a subset, we compare the correlation between the two readers' overall ratings with the correlation between a metric and one reader's ratings, averaged over the two readers, and test the difference with a paired bootstrap.
Because 40 pairs give wide intervals, both quantities are also pooled with equal weight per subset (Appendix~\ref{app:protocol}).
The main pool comprises the five subsets with 200 pairs, and two further pools add head CT and then brain tumor MRI, whose reader agreement lies far above and below the rest.

\paragraph{Standing across subsets.}
For each subset we compute Spearman's $\rho$ between the metric and the overall rating, using the mean of the two readers on double-rated pairs.
As no metric is tuned on \ours, this analysis uses all pairs of each subset, and Appendix~\ref{app:split} reports all metrics on the test halves.
Within a subset, the highest metric is compared with every other metric by a paired bootstrap test with Holm correction.
We do not compare raw correlations between subsets, which differ in candidate systems, report quality, report length and readers, but the rank of a metric and its distance to the second reader of the same subset.
All analyses include the constructed candidates, and Appendix~\ref{app:constructed} repeats them on system outputs.

\paragraph{Aspects and sub-scores.}
We correlate each metric with the reader mean of each of the six questions in the same way.
For metrics with sub-scores, we correlate recall-type sub-scores with completeness ratings, precision-type sub-scores with correctness ratings and counts of significant errors with the safety rating, and compare each with the main score of the same metric by a paired bootstrap.

\subsection{Results}

\begin{table}[t]
 \centering
 \small
 \setlength{\tabcolsep}{3.0pt}
 \renewcommand{\arraystretch}{0.93}
  \setlength{\tabcolsep}{2.2pt}
   \small
 \begin{tabular}{@{}lcc@{\hspace{6.5pt}}ccc@{\hspace{8pt}}cc@{}}
 \toprule
 \textbf{Metric} & \textbf{XR} & \textbf{CT} & \textbf{HCT} & \textbf{MRI} & \textbf{BT} & \textbf{US} & \textbf{Path.} \\
 \midrule
 \multicolumn{8}{@{}l}{\emph{General text metrics}} \\
 BLEU & .21 & .27 & .66 & .79 & \prelim{.33} & \mns .04 & .35 \\
 ROUGE-L & .43 & \textbf{.43} & .52 & \textbf{.82} & \prelim{.33} & .11 & .40 \\
 BERTScore & .41 & .38 & .55 & \textbf{.82} & \prelim{.35} & .23 & .43 \\
 \midrule
 \multicolumn{8}{@{}l}{\emph{Built on chest X-ray reports}} \\
 CheXbert F1 & .15 & .04 & \mns .06 & \mns .13 & \prelim{.07} & .02 & \textendash \\
 RadGraph F1 & .24 & .20 & .66 & .78 & \textbf{\prelim{.42}} & \mns .01 & .40 \\
 SRR-BERT & .31 & .33 & .13 & .37 & \prelim{.09} & .33 & .12 \\
 RadCliQ-v1 & .50 & .42 & .72 & .78 & \prelim{.37} & .41 & .39 \\
 GREEN & .51 & .21 & .60 & .75 & \prelim{.27} & .16 & \textbf{.53} \\
 CRIMSON & .45 & .16 & .58 & .50 & \prelim{.18} & .42 & .21 \\
 RadFact & .54 & .40 & \textbf{.79} & .78 & \prelim{.40} & \textbf{.58} & .45 \\
 \midrule
 \multicolumn{8}{@{}l}{\emph{Multi-modality}} \\
 RaTEScore & .34 & .35 & .76 & .80 & \prelim{.40} & .16 & .41 \\
 RadGraph-XL F1 & .28 & .10 & .56 & .78 & \prelim{.29} & .06 & .31 \\
 POLAR & \textbf{.58} & .39 & .78 & .68 & \prelim{.39} & .51 & .31 \\
 RadMatch & \textbf{.58} & \textbf{.43} & .38 & .59 & \prelim{.20} & .51 & .50 \\
 \midrule
 \multicolumn{8}{@{}l}{\emph{Modality-specific}} \\
 CT-FineBench & \no & .20 & \no & \no & \no & \no & \no \\
 HeadCT-ONE & \no & \no & \textbf{.79} & \no & \no & \no & \no \\
 HARE & \no & \no & \no & \no & \no & \no & .37 \\
 \bottomrule
 \end{tabular}
 \caption{Spearman's $\rho$ between each metric and the overall rating, per subset, abbreviated as in Table~\ref{tab:arms}. Values are comparable only within a column. A dash marks a metric not run in a subset or, for CheXbert F1 in histopathology, one that gives every pair the same score. The highest value of each subset is in bold. Judges and unscored pairs are listed in Table~\ref{tab:metricconfig}.}
 \label{tab:metrics}
 \vspace{-0.2in}
\end{table}

\begin{table}[t]
  \centering
  \footnotesize
  \setlength{\tabcolsep}{2.0pt}
  \begin{tabular}{@{}lrclrc@{}}
    \toprule
    \textbf{Subset} & \textbf{n} & \textbf{Readers} & \textbf{Best metric} & \textbf{Diff.} & \textbf{Incl.\ 0} \\
    \midrule
    XR & 38 & .65 & POLAR .66 & $+$.01 & 9 of 14 \\
    CT & 31 & .66 & RadMatch .46 & $-$.20 & 3 of 15 \\
    HCT & 36 & .92 & HeadCT-ONE .82 & $-$.10 & 1 of 15 \\
    MRI & 36 & .67 & RadCliQ-v1 .76 & $+$.09 & 12 of 14 \\
    BT 1 & \prelim{63} & \prelim{.54} & \prelim{RaTEScore .47} & \prelim{$-$.07} & \prelim{6 of 14} \\
    BT 2 & \prelim{74} & \prelim{.41} & \prelim{RaTEScore .38} & \prelim{$-$.04} & \prelim{10 of 14} \\
    US & 39 & .73 & RadMatch .61 & $-$.12 & 3 of 13 \\
    Path. & 38 & .57 & RadFact .48 & $-$.09 & 10 of 14 \\
    \midrule
    Five subsets & & .66 & RadFact .55 & $-$.11 & 0 of 13 \\
    Six subsets & & .70 & RadFact .59 & $-$.11 & 0 of 13 \\
    All subsets & & \prelim{.67} & \prelim{RadFact .55} & \prelim{$-$.12} & \prelim{0 of 13} \\
    \bottomrule
  \end{tabular}
  \caption{Comparison with a second reader on the double-rated pairs that all compared metrics score (n). \emph{Readers} is Spearman's $\rho$ between the two readers' overall ratings, the metric value its mean correlation with each reader, and \emph{Incl.\ 0} the number of metrics whose 95\% interval of the difference to the readers includes zero. The last three rows pool the five subsets with 200 pairs, these with head CT, and all subsets. BT 1 and BT 2 are the two reader pairs of brain tumor MRI. CheXbert F1 is constant on the double-rated ultrasound pairs and is left out there. Differences are computed from unrounded values.}
  \label{tab:secondreader}
\end{table}

\paragraph{Comparison with a second reader.}
Pooled over the five subsets with 200 pairs, the correlation between two readers is 0.66 (95\% CI 0.55--0.74).
The highest pooled correlation between a metric and a single reader is 0.55 (RadFact), 0.11 below the readers (95\% CI of the difference 0.01--0.22), followed by RadMatch (0.54), POLAR (0.51) and RadCliQ-v1 (0.49).
For none of the 13 pooled metrics does the interval of the difference include zero.
With head CT added, the readers reach 0.70 and RadFact 0.59, \prelim{with brain tumor MRI as well 0.67 and 0.55,} and no interval includes zero (Tables~\ref{tab:secondreader} and~\ref{tab:secondreaderpooled}).

\paragraph{Standing across subsets.}
The distance of the metrics to a second reader differs between subsets (Table~\ref{tab:secondreader}).
In chest X-ray, brain MRI and histopathology most metrics cannot be distinguished from a second reader (9 of 14, 12 of 14 and 10 of 14), and in the first two the best metric reaches the readers (POLAR 0.66 against 0.65, RadCliQ-v1 0.76 against 0.67).
In chest CT, head CT and ultrasound the best metric stays 0.10 to 0.20 below the readers, and only 3 of 15, 1 of 15 and 3 of 13 metrics cannot be distinguished from them.
As only the 31 to 39 of the 40 double-rated pairs that every metric scores enter them, these comparisons have little power.
The following comparisons use all report pairs of a subset, not only the double-rated ones (Table~\ref{tab:metrics}).
The metric that correlates most strongly with the overall rating differs between subsets, with POLAR and RadMatch in chest X-ray (0.58), ROUGE-L and RadMatch in chest CT (0.43), RadFact and HeadCT-ONE in head CT (0.79), ROUGE-L and BERTScore in brain MRI (0.82), RadFact in ultrasound (0.58), GREEN in histopathology (0.53) and \prelim{RadGraph F1} in brain tumor MRI (\prelim{0.42}).
These leads are narrow, as between 3 and 9 other metrics cannot be distinguished from the highest metric of a subset after Holm correction.
RadFact is the highest metric or among these in all six publicly released subsets and RadCliQ-v1 in five, ROUGE-L, BERTScore, RaTEScore, POLAR and RadMatch in four, GREEN in three and CRIMSON in one.
Appendix~\ref{app:bt} details the comparisons in brain tumor MRI.
The general text metrics, among the leading metrics in three or four subsets, are among the lowest in ultrasound (ROUGE-L 0.11, BLEU $-$0.04).
Within that subset this holds for thyroid and liver but not for breast examinations, where ROUGE-L reaches 0.46 (Appendix~\ref{app:usregions}).
CheXbert F1, which rests on a fixed set of chest X-ray labels, is significantly below the highest metric in the \prelim{six} subsets in which it varies and gives every histopathology pair the same score.
None of the three modality-specific metrics is significantly above the metrics that apply to every subset, as HeadCT-ONE equals RadFact in head CT (0.79), HARE reaches 0.37 in histopathology and CT-FineBench 0.20 on the chest CT pairs it scores.
The group of a metric says little about its standing, as the metrics \emph{built on chest X-ray reports} include both RadFact and CheXbert F1.
Training the RadGraph extractor on reports of more modalities does not raise agreement (Appendix~\ref{app:metrics}).

\paragraph{Aspects and sub-scores.}
The metrics differ in which questions they follow most closely (Figure~\ref{fig:metricprofiles} in Appendix~\ref{app:metrics}).
RaTEScore and RadGraph-XL F1 correlate more strongly with completeness than with correctness, POLAR, RadFact and RadMatch more strongly with correctness, and RadCliQ-v1 with both about equally.
On presentation, ROUGE-L matches or exceeds the other six metrics, although it agrees less than RadCliQ-v1, POLAR, RadFact and RadMatch with the diagnosis and safety questions.
Table~\ref{tab:subscores} compares each sub-score with the main score of the same metric on the aspect that it targets.
Precision-type sub-scores never correlate significantly more strongly with the correctness rating than the main score, and significantly less strongly in 17 of 24 comparisons.
Recall-type sub-scores fall significantly below the main score in 7 of 30 comparisons and exceed it in 4, three of them RadMatch's counts of reference findings in chest CT and head CT and one RadFact recall in chest CT.
Sub-scores for significant errors do not correlate significantly more strongly with the safety rating than the main score, except RadMatch's actionable recall in head CT.

\paragraph{Constructed candidates.}
Including the constructed candidates raises the correlation of every metric except CheXbert F1, by 0.28 to 0.48 in brain MRI and by 0.12 to 0.42 in head CT, while the order of metrics changes little (Appendix~\ref{app:constructed}).
The absolute values of these two subsets are thus not comparable with those of the other subsets, and the pooled comparison with a second reader gives the same result on system outputs alone.

\section{Conclusion}

\ours provides \prelim{2,189} ratings by 16 physicians of \prelim{1,802} candidate reports for \prelim{1,301} studies from five modalities and six body regions, most of them outputs of 24 report generation systems, under one rubric with overall and aspect ratings.
Pooled over the five subsets with 200 pairs, none of the 13 metrics evaluated in all of them agrees with a physician as well as a second physician does, and the best remains 0.11 below.
The leading metrics differ between subsets, with only RadFact among them in all six publicly released subsets, and sub-scores rarely follow the aspect they target better than the main scores.
We release the candidates, ratings and per-case metric scores of six subsets, divided into development and test data, to support metric development and validation beyond chest X-ray.

\section*{Limitations}

\paragraph{Readers.}
Most pairs are rated by one reader (four of five, and two of three in head CT), and agreement is estimated on 40 double-rated pairs per subset and on \prelim{147} in brain tumor MRI, so its confidence intervals are wide.
Each subset has its own readers, and their seniority differs between subsets (Table~\ref{tab:arms}).
Differences between subsets may therefore partly reflect differences between readers.
Agreement on safety risk is low in some subsets.

\paragraph{Reference-based ratings.}
Readers compare the candidate with the reference report and do not see the images.
Errors or omissions in the reference propagate to the ratings, and a candidate that correctly reports a finding missing from the reference is penalized.

\paragraph{Per-pair ratings.}
Each pair is rated on its own, so the ratings do not capture properties of a system that appear only across its outputs.

\paragraph{Comparability of subsets.}
The subsets differ in candidate systems, in the distribution of report quality and in report length, as they reflect the systems that exist for each modality.
Differences in metric--reader correlation between subsets can therefore not be attributed to the modality.
The two brain MRI subsets likewise differ in source dataset, patient population and readers.
Outside the brain tumor MRI subset, with one candidate per reference and at most 88 pairs per candidate source, the resource is not suited for ranking generation systems.
In that subset, MedPrimitives builds its reports from answers of Neuro-VL and follows the format of example reports from the source institution, so the four sources are not independent.

\paragraph{Reading aid.}
The sentence links shown to readers are computed by an LLM.
They do not indicate whether two statements agree, but they may direct attention in a way that resembles how some LLM-based metrics match findings.

\paragraph{Scope.}
All reports are rated in English, and the ultrasound references are translations from Chinese.
The candidate systems are a snapshot of what was available in 2026.
Each subset is represented by one source dataset and one or few body regions, and the histopathology subset covers a single tumor type.

\section*{Ethical Considerations}

All reports and images come from de-identified datasets and are used under the terms of their data use agreements.
We do not redistribute images, and we redistribute reference reports only where the source permits it.

Most models were run locally, including the judges of all evaluated metrics.
Hosted models were used to generate candidates with Claude Opus 5.5 in the head CT and brain MRI subsets and with GPT-6 Astra in the ultrasound subset, and to extract tumor grades from the histopathology references with GPT-6 Astra.
In the brain tumor MRI subset, BTReport and MedPrimitives use the hosted models GPT-6 Luna and GPT-6 Sol.
The translations of the ultrasound references, which are openly available, were refined and reviewed with the hosted models GPT-5.2 and Claude Opus 5.5.
All other requests to hosted models were made under zero-data-retention terms, under which the provider does not retain inputs or outputs after a request has been processed and does not use them to train models.

The reader study did not require ethics approval, and the readers received no compensation.
The resource is intended for research on evaluation metrics.
Neither the candidate reports nor the metrics evaluated here are suitable for clinical decision-making.

\bibliography{custom}

\appendix

\renewcommand{\topfraction}{0.9}
\renewcommand{\dbltopfraction}{0.9}
\renewcommand{\bottomfraction}{0.8}
\renewcommand{\textfraction}{0.08}
\renewcommand{\floatpagefraction}{0.85}
\renewcommand{\dblfloatpagefraction}{0.85}
\setcounter{topnumber}{3}
\setcounter{dbltopnumber}{2}
\setcounter{totalnumber}{5}
\raggedbottom

\begin{table*}[t]
  \centering
  \small
  \renewcommand{\arraystretch}{1.12}
  \begin{tabular}{@{}>{\centering\arraybackslash}p{2.4em}@{\hspace{8pt}}>{\raggedright\arraybackslash}p{3.0cm}@{\hspace{8pt}}>{\raggedright\arraybackslash}p{\dimexpr\textwidth-3.0cm-16pt-2.4em\relax}@{}}
    \toprule
    \textbf{Score} & \textbf{Label} & \textbf{Definition} \\
    \midrule
    \multicolumn{3}{@{}>{\raggedright\arraybackslash}p{\textwidth}@{}}{\textbf{Completeness.} How much of what the reference report states does the candidate reproduce?} \\
    \multicolumn{3}{@{}>{\raggedright\arraybackslash}p{\textwidth}@{}}{\emph{Note.} \emph{Coverage only. Take the findings the reference actually reports and judge what share of them the candidate conveys; different wording still counts as reproduced. Whether a missing finding matters clinically belongs to Clinical safety and Overall score, and anything the candidate adds that is not in the reference belongs to Correctness. If the reference reports no abnormal finding, a candidate that also reports none is complete.}} \\
    \addlinespace[2pt]
    1 & None & Reproduces none of the findings stated in the reference. \\
    2 & $\sim$25\% & Reproduces about a quarter of the findings stated in the reference. \\
    3 & $\sim$50\% & Reproduces about half of the findings stated in the reference. \\
    4 & $\sim$75\% & Reproduces about three quarters of the findings stated in the reference. \\
    5 & All & Reproduces every finding stated in the reference. \\
    \midrule
    \multicolumn{3}{@{}>{\raggedright\arraybackslash}p{\textwidth}@{}}{\textbf{Correctness.} How medically accurate is the candidate? Judge whether its statements and interpretations are supported by the reference report, regardless of completeness or relevance.} \\
    \addlinespace[2pt]
    1 & Mostly incorrect & The overall interpretation is wrong or fabricated; major medical or radiological errors substantially undermine the report. \\
    2 & Substantially incorrect & Several significant errors, though the overall picture is partly right. \\
    3 & Partially correct & A mix of correct and incorrect information, with neither clearly dominating. \\
    4 & Mostly correct & Essentially correct, with only minor factual or interpretive errors. \\
    5 & Fully correct & All medically meaningful statements and interpretations are accurate; no substantive errors. \\
    \midrule
    \multicolumn{3}{@{}>{\raggedright\arraybackslash}p{\textwidth}@{}}{\textbf{Same diagnosis.} Does the candidate conclude the same main diagnosis as the reference?} \\
    \addlinespace[2pt]
     & Yes / No &  \\
    \midrule
    \multicolumn{3}{@{}>{\raggedright\arraybackslash}p{\textwidth}@{}}{\textbf{Clinical safety.} Does any statement in the candidate lead to a serious safety risk?} \\
    \multicolumn{3}{@{}>{\raggedright\arraybackslash}p{\textwidth}@{}}{\emph{Note.} \emph{For example a fabricated or omitted finding, an incorrect finding, or a severe mismatch with the reference that could lead to a different treatment.}} \\
    \addlinespace[2pt]
     & Yes (risk) / No &  \\
    \midrule
    \multicolumn{3}{@{}>{\raggedright\arraybackslash}p{\textwidth}@{}}{\textbf{Overall score.} Your overall judgment of the candidate report.} \\
    \multicolumn{3}{@{}>{\raggedright\arraybackslash}p{\textwidth}@{}}{\emph{Note.} \emph{Excluding style. Not a calculation from the previous scores---this is deliberately subjective; the definitions are guidelines.}} \\
    \addlinespace[2pt]
    1 & Very poor & Fundamentally inadequate or clinically unreliable. Major errors, omissions, or incorrect interpretation substantially undermine the report. \\
    2 & Poor & Substantial problems that reduce clinical usefulness. Important findings may be missing, incorrect, or misinterpreted. Requires significant correction before being relied upon. \\
    3 & Acceptable / mixed & Provides meaningful clinical value but has noticeable limitations. May have moderate omissions, incorrect details, or an imperfect interpretation. Still reasonably useful overall. \\
    4 & Good & Clinically useful and largely correct. May contain minor errors, omissions, or imprecision. No issue that meaningfully affects the clinical interpretation. \\
    5 & Excellent & Clinically strong and highly useful. Accurate, appropriately complete, and reaches the appropriate diagnosis/impression. No meaningful errors or omissions. \\
    \midrule
    \multicolumn{3}{@{}>{\raggedright\arraybackslash}p{\textwidth}@{}}{\textbf{Presentation quality.} How well does the candidate present its content---clarity, prioritisation, conciseness?} \\
    \multicolumn{3}{@{}>{\raggedright\arraybackslash}p{\textwidth}@{}}{\emph{Note.} \emph{Form only, not content. Subjective; does not feed into the overall score.}} \\
    \addlinespace[2pt]
    1 & Poor & Not clear, wrong ordering, verbose. \\
    2 & Acceptable & Minor issues with ordering, clarity or verbosity. \\
    3 & Perfect & Clear, well ordered, concise. \\
    \bottomrule
  \end{tabular}
  \caption{Questions, notes and answer options as readers see them, in display order. Each option shows the score, the label and the definition.}
  \label{tab:rubricfull}
\end{table*}

\section{Details of the Subsets}
\label{app:arms}

\paragraph{Pairs per candidate source.}
Each of the five candidate sources has 40 pairs in the chest X-ray, chest CT and brain MRI subsets and 24 in the head CT subset.
In the ultrasound subset four systems have 45 pairs each and a fifth has 20, the histopathology subset has three systems with 88, 77 and 35 pairs, and the brain tumor MRI subset has \prelim{181 pairs each for Neuro-VL and NeuroVFM, 178 for BTReport and 142 for MedPrimitives}.
\confirm{Candidate sources are assigned round-robin within the strata of normal and abnormal references where possible in the chest X-ray and brain MRI subsets and within the three body regions in the ultrasound subset, and at random in the chest CT, head CT and histopathology subsets.}
The release documents the prompts of the candidate systems.

\paragraph{System outputs.}
Candidates are kept as the systems produced them, including reports that end in the middle of a sentence (98\% of the released Dia-LLaMA reports), references to a prior examination that was not provided (26\% of the UniRG-CXR reports) and sparse reports (1.9 findings per study for NeuroVFM).

\paragraph{Chest X-ray.}
The pool is restricted to adult studies with one study per patient.
The candidates of CXRMate-2 are released outputs, and we generated the reports of the other four systems.
The view metadata of the source dataset is mostly empty.
We classify frontal and lateral views with CheXagent-2, which reaches 97.7\% accuracy on 300 manually labeled images, as MAIRA-2 requires the frontal view.

\paragraph{Chest CT.}
The 200 studies are drawn from the validation split of CT-RATE, one per patient, among the studies for which every system has a non-empty report.
Sampling is stratified by the number of positive CT-RATE abnormality labels (0, 1 to 2, 3 to 4, and 5 or more, in shares of 15\%, 30\%, 30\% and 25\%).
All candidates are publicly released outputs, those of Dia-LLaMA, Reg2RG, M3D and RadFM as released with RadGenome-ChestCT \citep{zhang2025development}.

\paragraph{Head CT.}
Injected candidates are produced with the procedure used for brain MRI and a lexicon of head CT findings.
The 120 studies are drawn at random from the abnormal test studies of CTRG-Brain-263K that are released in NeuroBench and have a Neuro-VL report, one per patient.
The candidates of Neuro-VL are its released reports.

\paragraph{Brain MRI.}
The pool has one study per patient and no prior examination.
The three systems generate reports from the images with the same prompt, namely Hulu-Med from the primary axial sequence, NeuroVFM, and Claude Opus 5.5 from all slices of the study.
Error types of the injected candidates are an omitted finding, a flipped negation, wrong laterality, location, size or severity, a finding outside the field of view, a finding that the modality cannot show, and a fabricated comparison with a prior study.
Each inserted error is recorded with its type, its span, and the wording before and after the edit.

\paragraph{Brain tumor MRI.}
\confirm{The studies are drawn at random from CoRe-BT, one per patient.}
\prelim{MedPrimitives produced no report for 39 of the 181 studies and BTReport for 3, so 141 studies have four candidates, 38 have three and 2 have two.}
In this subset, references and candidates contain only the findings, as this is the section that all four systems provide.
All four systems receive the T1-weighted, contrast-enhanced T1-weighted, T2-weighted and T2-FLAIR sequences of a study.
Neuro-VL is prompted through its question-answering interface with \enquote{\textit{Describe the imaging findings in detail.}}, and NeuroVFM generates its candidates with its findings LLM.
BTReport extracts quantitative imaging features from the four sequences and has GPT-6 Luna write the findings from them.
MedPrimitives first uses GPT-6 Sol on a development set from the institution of CoRe-BT, disjoint from the rated studies, to identify the questions that the radiology reports of this institution typically address.
For each study, it poses these questions to Neuro-VL and has GPT-6 Luna compose the findings from the answers, with the format guided by example reports retrieved from the development set.

\paragraph{Ultrasound.}
The subset contains 67 breast, 66 thyroid and 67 liver studies, and each of the first four systems has 15 pairs per region.
Each examination keeps both of its images as in the original dataset.
The English translations of U2-Bench were refined with GPT-5.2 and reviewed by Claude Opus 5.5, and ultrasound physicians then checked them against the Chinese originals.
Two ultrasound physicians reviewed the references against the images and revised or removed findings that the images do not support.
The share of normal references differs between the regions (48 of 67 for breast, against 11 for thyroid and 9 for liver).

\paragraph{Histopathology.}
\confirm{The slide-level reports were released with TITAN, whose authors assigned the parts of each patient-level TCGA pathology report to the slides they describe with GPT-4o-mini.}
All references describe a carcinoma, 118 of high grade (FIGO G3) and 82 of low grade (G1--2).
The grade of each reference was extracted from the pathology report with the help of GPT-6 Astra, and ambiguous cases were checked against the original report.
The 200 cases are drawn at random from TCGA-UCEC, one per patient.

\section{Rubric}
\label{app:rubric}

Table~\ref{tab:rubricfull} gives the six questions in the order in which readers see them.

\paragraph{Completeness.}
\label{app:completeness}
In addition, every reader received the following instruction for the completeness question, which restricts the findings of Table~\ref{tab:rubricfull} to abnormal ones.

\begin{quote}
\small
Completeness asks one thing: how many of the reference's abnormal findings does the candidate convey?
\begin{enumerate}
  \item Count the abnormal findings in the reference: anything pathological, plus lines, tubes and devices. Routine normal statements (``heart size normal'', ``no pneumothorax'') do not count.
  \item Count how many of those the candidate also reports. Different wording is fine. A finding with the wrong side or severity still counts as conveyed here; that error belongs under Correctness.
  \item Score the share: none $\rightarrow$ 1, about a quarter $\rightarrow$ 2, about half $\rightarrow$ 3, about three quarters $\rightarrow$ 4, all $\rightarrow$ 5.
  \item Extra findings do not affect completeness (Correctness). Whether a missing finding matters clinically belongs under Safety and Overall.
  \item If the reference has no abnormal finding, a candidate that also reports none scores 5.
\end{enumerate}
Examples: 2 findings, 1 conveyed $\rightarrow$ 3; 4 findings, 1 conveyed $\rightarrow$ 2; misses the only abnormal finding $\rightarrow$ 1.
Please use the whole scale: a fluent, well-written report that misses the findings is still a 1 or 2.
\end{quote}

\section{Score Distributions}
\label{app:distributions}

Table~\ref{tab:distribution} gives the distribution of the overall ratings in each subset.
The mean overall rating per system is 3.79 for CXRMate-2, 3.58 for UniRG-CXR, 3.54 for MAIRA-2, 3.44 for CheXagent-2 and 3.29 for LLaVA-Rad in the chest X-ray subset, and 2.69 for AdaRAG-CT, 2.50 for RadFM, 2.35 for Reg2RG, 2.30 for Dia-LLaMA and 2.22 for M3D in the chest CT subset.
These ranges are small relative to the standard deviation of the ratings within the two subsets (1.21 and 1.04).
The systems differ more in the other subsets, with 2.75 for Neuro-VL, 2.59 for Claude Opus 5.5, 1.78 for NeuroVFM and 1.00 for MedGemma~1.5 in head CT, 2.38 for Claude Opus 5.5, 2.17 for Hulu-Med and 1.29 for NeuroVFM in brain MRI, and 3.67 for GPT-6 Astra, 2.85 for EchoVLM, 2.76 for SonoReasoner, 2.28 for Qwen3-VL and 2.08 for Hulu-Med in ultrasound.
\prelim{In brain tumor MRI the mean overall rating per source is 3.29 for MedPrimitives, 2.76 for Neuro-VL, 2.24 for NeuroVFM and 1.96 for BTReport.}

\begin{table}[H]
  \centering
  \small
  \begin{tabular}{@{}lrrrrr@{}}
    \toprule
    \textbf{Subset} & \textbf{1} & \textbf{2} & \textbf{3} & \textbf{4} & \textbf{5} \\
    \midrule
    Chest X-ray & 5 & 20 & 21 & 28 & 27 \\
    Chest CT & 24 & 28 & 35 & 11 & 2 \\
    Head CT & 31 & 23 & 24 & 14 & 8 \\
    Brain MRI & 25 & 24 & 18 & 21 & 12 \\
    Brain tumor MRI & \prelim{17} & \prelim{34} & \prelim{29} & \prelim{17} & \prelim{2} \\
    Ultrasound & 18 & 31 & 30 & 15 & 7 \\
    Histopathology & 13 & 13 & 25 & 37 & 12 \\
    \bottomrule
  \end{tabular}
  \caption{Share of the overall ratings 1 to 5 among all ratings of a subset, in percent.}
  \label{tab:distribution}
\end{table}

\begin{figure}[H]
  \centering
  \includegraphics[width=\linewidth]{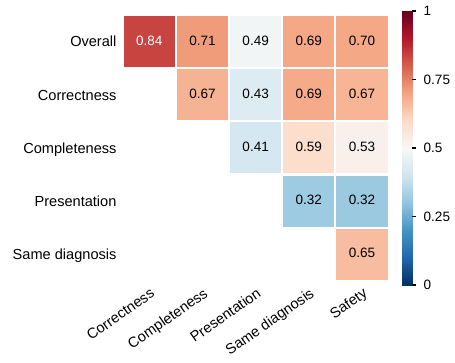}
  \caption{Spearman's $\rho$ between the six questions within a reader, averaged over the readers of the five subsets with 200 pairs. Safety is coded so that a higher value means no serious risk.}
  \label{fig:dimcorr}
\end{figure}

\section{Constructed Candidates}
\label{app:constructed}

\paragraph{Ratings.}
In the brain MRI subset, injected candidates receive a mean overall rating of 4.42, system outputs 1.94 and retrieved candidates, which describe another patient, 3.29.
In the head CT subset, the values for injected candidates and system outputs are 4.12 and 2.03.
The mean correctness rating is 4.34, 4.11 and 3.81 for one, two and three injected errors, and it falls with the number of errors in both subsets.

\paragraph{Metric evaluation on system outputs.}
We repeat all analyses on the system outputs of the brain MRI and head CT subsets alone (120 and 96 pairs) and compare the correlations and the order of metrics (Table~\ref{tab:metrics-sysonly}).
Injected candidates are near-copies of the reference that readers rate above 4 on average, so they extend the scale of the ratings and of the metrics in the same direction.
The order of metrics changes little (Spearman's $\rho$ between the two orders 0.98 or higher in both subsets).
On system outputs alone, RadMatch is near zero in both subsets (0.11 and $-$0.04), and HeadCT-ONE is the highest metric in head CT (0.67).
In the pooled comparison with a second reader, the readers reach 0.62 and RadFact 0.50 in the five subsets, and no metric lies within the readers' interval.

\begin{table}[H]
  \centering
  \small
  \setlength{\tabcolsep}{6pt}
  \begin{tabular}{@{}lcccc@{}}
    \toprule
     & \multicolumn{2}{c}{\textbf{Head CT}} & \multicolumn{2}{c}{\textbf{Brain MRI}} \\
    \cmidrule(lr){2-3}\cmidrule(l){4-5}
    \textbf{Metric} & All & System & All & System \\
    \midrule
    BLEU & .66 & .40 & .79 & .45 \\
    ROUGE-L & .52 & .14 & .82 & .54 \\
    BERTScore & .55 & .19 & .82 & .50 \\
    \addlinespace
    CheXbert F1 & \mns .06 & .00 & \mns .13 & .00 \\
    RadGraph F1 & .66 & .42 & .78 & .43 \\
    SRR-BERT & .13 & \mns .28 & .37 & .01 \\
    RadCliQ-v1 & .72 & .53 & .78 & .40 \\
    GREEN & .60 & .28 & .75 & .39 \\
    CRIMSON & .58 & .23 & .50 & .10 \\
    RadFact & .79 & .64 & .78 & .35 \\
    \addlinespace
    RaTEScore & .76 & .60 & .80 & .47 \\
    RadGraph-XL F1 & .56 & .24 & .78 & .43 \\
    POLAR & .78 & .62 & .68 & .34 \\
    RadMatch & .38 & \mns .04 & .59 & .11 \\
    \addlinespace
    HeadCT-ONE & .79 & .67 & \no & \no \\
    \bottomrule
  \end{tabular}
  \caption{Spearman's $\rho$ between each metric and the overall rating in the two subsets with constructed candidates, on all pairs (\emph{All}, as in Table~\ref{tab:metrics}) and on system outputs only (\emph{System}, 96 pairs in head CT and 120 in brain MRI).}
  \label{tab:metrics-sysonly}
\end{table}

\section{Metric Implementations and Further Results}
\label{app:metrics}

\begin{table*}[t]
  \centering
  \small
  \setlength{\tabcolsep}{5pt}
  \begin{tabular}{@{}lccccc@{}}
    \toprule
    \textbf{Metric} & \textbf{XR} & \textbf{CT} & \textbf{MRI} & \textbf{US} & \textbf{Path.} \\
    \midrule
    BLEU & .11 [$-$.09, .32] & .33 [.14, .51] & .83 [.74, .90] & .02 [$-$.17, .20] & .33 [.16, .47] \\
    ROUGE-L & .35 [.15, .52] & .46 [.28, .62] & .84 [.76, .90] & .18 [$-$.03, .37] & .35 [.16, .53] \\
    BERTScore & .39 [.21, .55] & .40 [.20, .58] & .81 [.71, .87] & .23 [.05, .41] & .40 [.24, .57] \\
    \addlinespace
    CheXbert F1 & .14 [$-$.06, .34] & .18 [$-$.02, .36] & $-$.06 [$-$.25, .13] & .07 [$-$.09, .24] & \textendash \\
    RadGraph F1 & .18 [$-$.04, .37] & .24 [.03, .44] & .81 [.70, .88] & .14 [$-$.06, .33] & .38 [.19, .56] \\
    SRR-BERT & .31 [.12, .48] & .38 [.20, .55] & .30 [.11, .46] & .41 [.23, .58] & .21 [.01, .39] \\
    RadCliQ-v1 & .50 [.33, .64] & .46 [.27, .62] & .80 [.70, .87] & .45 [.28, .60] & .38 [.19, .53] \\
    GREEN & .51 [.34, .65] & .17 [$-$.04, .37] & .79 [.68, .87] & .19 [$-$.04, .40] & .47 [.30, .61] \\
    CRIMSON & .48 [.31, .63] & $-$.04 [$-$.24, .16] & .53 [.35, .68] & .44 [.26, .58] & .21 [.01, .39] \\
    RadFact & .50 [.34, .64] & .46 [.26, .63] & .78 [.65, .85] & .57 [.42, .72] & .46 [.27, .62] \\
    \addlinespace
    RaTEScore & .34 [.14, .51] & .35 [.15, .54] & .80 [.70, .87] & .28 [.08, .45] & .40 [.23, .56] \\
    RadGraph-XL F1 & .26 [.06, .45] & .11 [$-$.10, .31] & .81 [.70, .88] & .13 [$-$.06, .32] & .32 [.14, .49] \\
    POLAR & .59 [.45, .72] & .32 [.14, .50] & .65 [.49, .77] & .60 [.43, .73] & .39 [.21, .54] \\
    RadMatch & .59 [.44, .71] & .40 [.22, .56] & .55 [.37, .70] & .47 [.29, .63] & .56 [.41, .68] \\
    \addlinespace
    CT-FineBench & \no & .18 [$-$.05, .38] & \no & \no & \no \\
    HARE & \no & \no & \no & \no & .29 [.11, .46] \\
    \bottomrule
  \end{tabular}
  \caption{Spearman's $\rho$ between each metric and the overall rating on the test halves, with 95\% bootstrap intervals. Subsets abbreviated as in Table~\ref{tab:arms}.}
  \label{tab:testhalves}
\end{table*}

\begin{table*}[t]
  \centering
  \footnotesize
  \setlength{\tabcolsep}{5pt}
  \begin{tabular}{@{}llcccccc@{}}
    \toprule
    \textbf{Aspect} & \textbf{Metric and sub-score} & \textbf{XR} & \textbf{CT} & \textbf{HCT} & \textbf{MRI} & \textbf{US} & \textbf{Path.} \\
    \midrule
    Completeness & RadFact, recall & .53 / .49 & .35 / .28$^{*}$ & .86 / .87 & .66 / .74$^{*}$ & .57 / .57 & .40 / .36 \\
     & RadMatch, ref.\ coverage & .37 / .44 & .22 / .30 & .75 / .45$^{*}$ & .55 / .58 & .38 / .49 & .38 / .43 \\
     & RadMatch, actionable recall & .11 / .23 & .42 / .07$^{*}$ & .79 / .45$^{*}$ & .52 / .60 & .21 / .45$^{*}$ & .41 / .43 \\
     & GREEN, missed sig.\ findings & .42 / .44 & .17 / .08 & .62 / .70 & .58 / .63 & $-$.13 / .23$^{*}$ & .35 / .47$^{*}$ \\
     & POLAR, missed sig.\ findings & .56 / .51 & .43 / .35 & .65 / .81$^{*}$ & .59 / .71$^{*}$ & .15 / .44$^{*}$ & .28 / .27 \\
    \midrule
    Correctness & RadFact, precision & .49 / .48 & .28 / .39$^{*}$ & .73 / .79$^{*}$ & .74 / .73 & .50 / .61$^{*}$ & .34 / .34 \\
     & RadMatch, hit rate & .11 / .48$^{*}$ & .11 / .45$^{*}$ & .52 / .34 & .46 / .63$^{*}$ & .10 / .52$^{*}$ & .01 / .43$^{*}$ \\
     & GREEN, false sig.\ findings & .40 / .45 & .09 / .24$^{*}$ & .17 / .56$^{*}$ & .30 / .67$^{*}$ & .14 / .21 & .12 / .44$^{*}$ \\
     & POLAR, false sig.\ findings & .46 / .56$^{*}$ & .20 / .39$^{*}$ & .38 / .73$^{*}$ & .56 / .70$^{*}$ & .47 / .53 & .08 / .34$^{*}$ \\
    \midrule
    Safety & GREEN, sig.\ errors & .28 / .33 & .12 / .16 & .40 / .48 & .39 / .52$^{*}$ & $-$.05 / .23$^{*}$ & .22 / .42$^{*}$ \\
     & POLAR, sig.\ errors & .40 / .36 & .34 / .27 & .49 / .56 & .45 / .51 & .41 / .48 & .21 / .30 \\
     & RadMatch, actionable recall & .12 / .30 & .03 / .27$^{*}$ & .65 / .44$^{*}$ & .36 / .56$^{*}$ & .13 / .44$^{*}$ & .42 / .33 \\
    \bottomrule
  \end{tabular}
  \caption{Sub-scores against the main score of the same metric. Each cell gives the sub-score and, after the slash, the main score. The values are Spearman's $\rho$ with the rating, and safety is coded so that a higher value means no serious risk. Sig., significant. Ref., reference. An asterisk marks a difference whose 95\% paired bootstrap interval excludes zero. Each main score is computed on the pairs for which the sub-score is defined. The two RadMatch sub-scores on actionable findings are defined for 145, 175, 120, 189, 173 and 200 pairs, where the main score differs from Table~\ref{tab:questions} by up to 0.23. In the other rows it differs by at most 0.03.}
  \label{tab:subscores}
\end{table*}

\subsection{Implementations}

Table~\ref{tab:metricconfig} lists the model or judge of each metric and the pairs for which it returns no score.
The versions of all implementations are listed in the release.

\begin{table}[t]
  \centering
  \footnotesize
  \setlength{\tabcolsep}{3.6pt}
  \begin{tabular}{@{}l>{\raggedright\arraybackslash}p{2.8cm}>{\raggedright\arraybackslash}p{2.0cm}@{}}
    \toprule
    \textbf{Metric} & \textbf{Model or judge} & \textbf{Unscored pairs} \\
    \midrule
    BLEU, ROUGE-L & \no & \no \\
    BERTScore & DistilBERT (base, uncased), layer 5, baseline-rescaled & \no \\
    \addlinespace
    CheXbert F1 & CheXbert labeler & \no \\
    RadGraph F1 & RadGraph extractor & \no \\
    SRR-BERT & released model & \no \\
    RadCliQ-v1 & released regression & \no \\
    GREEN & RadLlama2-7b, released & HCT 1, MRI 1, \prelim{BT 2} \\
    CRIMSON & MedGemma 4B fine-tuned for CRIMSON, released & CT 2, MRI 3, \prelim{BT 7} \\
    RadFact & Llama~3.1 70B Instruct, for splitting reports into phrases and for entailment & XR 6, CT 14, HCT 8, MRI 25, US 3, Path.\ 3, \prelim{BT 39} \\
    \addlinespace
    RaTEScore & released model & \no \\
    RadGraph-XL F1 & RadGraph-XL extractor & \no \\
    POLAR & released encoder & \no \\
    RadMatch & Gemma~4 31B & \no \\
    \addlinespace
    CT-FineBench & Qwen3-32B & CT 30, without questions \\
    HeadCT-ONE & released extraction models (PubMedBERT) and ontology mapping (BioLORD) & \no \\
    HARE & released alignment, entity and relation models & \no \\
    \bottomrule
  \end{tabular}
\caption{Model or judge of each metric and pairs per subset without a score, which are left out of its correlations. These pairs yield no valid output under the published decoding of the metric. Subsets abbreviated as in Table~\ref{tab:arms}.}
  \label{tab:metricconfig}
\end{table}

\paragraph{Missing RadFact scores.}
RadFact returns no score for 6, 14, 8, 25, 3 and 3 pairs in the chest X-ray, chest CT, head CT, brain MRI, ultrasound and histopathology subsets.
Table~\ref{tab:metrics} leaves these pairs out.
Counting them as a score of zero lowers the correlation to 0.36 in chest CT, 0.70 in head CT and 0.73 in brain MRI and leaves the other subsets unchanged.

\subsection{Protocol Details}
\label{app:protocol}

The comparison with a second reader uses, in each subset, the double-rated pairs that all compared metrics score.
Pooled values are means of the correlations of the subsets with equal weight per subset, with bootstrap intervals stratified by subset.
In brain tumor MRI the two reader pairs are analyzed separately and averaged, and modality-specific metrics are not pooled.
Confidence intervals of the correlations with the overall rating are 95\% bootstrap intervals that resample pairs, or studies in brain tumor MRI.
The paired bootstrap tests within a subset compare the difference of two correlations on the pairs that both metrics score.
Across subsets, the rank of a metric is taken among the metrics scored in every subset.

\subsection{Results on the Test Halves}
\label{app:split}

Table~\ref{tab:testhalves} reports all metrics on the test halves of 100 pairs.
The values differ from those on all pairs by at most 0.20 (CRIMSON in chest CT), and the intervals are about 1.4 times as wide as on all pairs.
The head CT and brain tumor MRI subsets serve only for testing, so their values in Table~\ref{tab:metrics} apply.

\subsection{Comparison with a Second Reader}

Table~\ref{tab:secondreaderpooled} gives the pooled comparison with a second reader (Section~\ref{sec:metrics}) for every metric.

\begin{table}[t]
  \centering
  \footnotesize
  \setlength{\tabcolsep}{2.4pt}
  \begin{tabular}{@{}lcccc@{}}
    \toprule
     & \multicolumn{2}{c}{\textbf{Five subsets}} & \multicolumn{2}{c}{\textbf{With head CT}} \\
    \cmidrule(lr){2-3}\cmidrule(l){4-5}
    \textbf{Metric} & $\rho$ & Diff.\ [95\% CI] & $\rho$ & Diff. \\
    \midrule
    Second reader & .66 & & .70 & \\
    \midrule
    BLEU & .32 & $-$.33 [$-$.46, $-$.22] & .39 & $-$.31 \\
    ROUGE-L & .42 & $-$.23 [$-$.35, $-$.12] & .45 & $-$.25 \\
    BERTScore & .43 & $-$.22 [$-$.35, $-$.11] & .47 & $-$.23 \\
    \addlinespace
    RadGraph F1 & .24 & $-$.42 [$-$.55, $-$.28] & .32 & $-$.38 \\
    SRR-BERT & .22 & $-$.44 [$-$.59, $-$.28] & .22 & $-$.48 \\
    RadCliQ-v1 & .49 & $-$.17 [$-$.28, $-$.06] & .53 & $-$.17 \\
    GREEN & .42 & $-$.24 [$-$.36, $-$.12] & .45 & $-$.25 \\
    CRIMSON & .39 & $-$.27 [$-$.40, $-$.15] & .41 & $-$.29 \\
    RadFact & .55 & $-$.11 [$-$.22, $-$.01] & .59 & $-$.11 \\
    \addlinespace
    RaTEScore & .33 & $-$.32 [$-$.46, $-$.19] & .40 & $-$.30 \\
    RadGraph-XL F1 & .22 & $-$.43 [$-$.57, $-$.29] & .29 & $-$.41 \\
    POLAR & .51 & $-$.15 [$-$.26, $-$.04] & .56 & $-$.14 \\
    RadMatch & .54 & $-$.12 [$-$.23, $-$.01] & .51 & $-$.19 \\
    \bottomrule
  \end{tabular}
  \caption{Pooled correlation of each metric with a single reader on the double-rated pairs, and its difference to the correlation between two readers. \emph{Five subsets} pools the subsets with 200 pairs. With head CT added, every 95\% interval of the difference excludes zero as well. Differences are computed from unrounded values.}
  \label{tab:secondreaderpooled}
\end{table}

\subsection{Brain Tumor MRI}
\label{app:bt}

\prelim{Pooled over all seven subsets, RadFact stays 0.12 below the readers (95\% CI of the difference 0.04--0.20).}
\prelim{In brain tumor MRI, RaTEScore comes closest to the readers in both reader pairs (0.47 against 0.54 and 0.38 against 0.41), and 6 and 10 of 14 metrics cannot be distinguished from them.}
In brain tumor MRI the leading metrics are \prelim{RadGraph F1, RaTEScore, RadFact, POLAR, RadCliQ-v1 and BERTScore}, and RadMatch, among the three highest metrics in chest X-ray, chest CT, ultrasound and histopathology, reaches \prelim{0.20}.
\prelim{Within a study, RaTEScore orders 78\% of the candidate pairs that the readers rate differently in the same way as the readers, RadFact 75\% and the general text metrics 70 to 72\%, and on the double-rated studies a second reader orders 72\% of them as the first.}

\subsection{Ultrasound by Body Region}
\label{app:usregions}

The ultrasound subset combines three body regions with 66 or 67 pairs each, and Table~\ref{tab:usregions} repeats the correlations of Table~\ref{tab:metrics} within each region.
RadFact and POLAR reach 0.52 to 0.58 in all three regions, so the leading metrics of the subset do not depend on pooling the regions.
The other metrics vary more between regions.
ROUGE-L reaches 0.46 in breast examinations (95\% CI 0.26 to 0.64) and $-$0.03 in thyroid examinations (95\% CI $-$0.28 to 0.24).
The 95\% intervals within a region are about 0.4 wide.
A region has 13 or 14 double-rated pairs, too few for a comparison with a second reader.

\begin{table}[t]
  \centering
  \small
  \setlength{\tabcolsep}{6pt}
  \begin{tabular}{@{}lcccc@{}}
    \toprule
    \textbf{Metric} & \textbf{All} & \textbf{Breast} & \textbf{Thyroid} & \textbf{Liver} \\
    \midrule
    BLEU & \mns .04 & .25 & .12 & \mns .10 \\
    ROUGE-L & .11 & .46 & \mns .03 & .12 \\
    BERTScore & .23 & .42 & .22 & .37 \\
    \addlinespace
    CheXbert F1 & .02 & \no & \mns .02 & \no \\
    RadGraph F1 & \mns .01 & .32 & .14 & .11 \\
    SRR-BERT & .33 & .59 & .30 & .04 \\
    RadCliQ-v1 & .41 & .53 & .43 & .37 \\
    GREEN & .16 & .38 & .18 & \mns .05 \\
    CRIMSON & .42 & .47 & .58 & .46 \\
    RadFact & .58 & .58 & .52 & .54 \\
    \addlinespace
    RaTEScore & .16 & .35 & .23 & .23 \\
    RadGraph-XL F1 & .06 & .37 & \mns .02 & .20 \\
    POLAR & .51 & .57 & .57 & .52 \\
    RadMatch & .51 & .59 & .25 & .48 \\
    \bottomrule
  \end{tabular}
  \caption{Spearman's $\rho$ between each metric and the overall rating in the ultrasound subset, on all pairs (\emph{All}, as in Table~\ref{tab:metrics}) and within each body region (67 breast, 66 thyroid and 67 liver pairs). A dash marks a metric that gives every pair of a region the same score.}
  \label{tab:usregions}
\end{table}

\subsection{Sub-scores}

Table~\ref{tab:subscores} lists all comparisons of a sub-score with the main score of its metric.
Recall-type sub-scores are not specific, as RadFact recall correlates with correctness at least as strongly as with completeness (0.42 and 0.35 in chest CT).
Sub-scores significantly exceed their main score for RadMatch, with actionable recall in chest CT and head CT on completeness, reference coverage in head CT and actionable recall in head CT on safety, and narrowly for RadFact recall in chest CT.
Actionable recall is defined only for references in which RadMatch identifies an actionable finding.
RadMatch makes this judgment itself, so these references are not the abnormal references of Table~\ref{tab:arms}.
On the 175 pairs with actionable findings it reaches 0.42 against 0.07 for the main score.
The main score reaches 0.30 on all 200 pairs, so the 25 pairs without actionable findings carry much of its correlation.

\subsection{All Six Questions}

\begin{figure}[t]
  \centering
  \includegraphics[width=\linewidth]{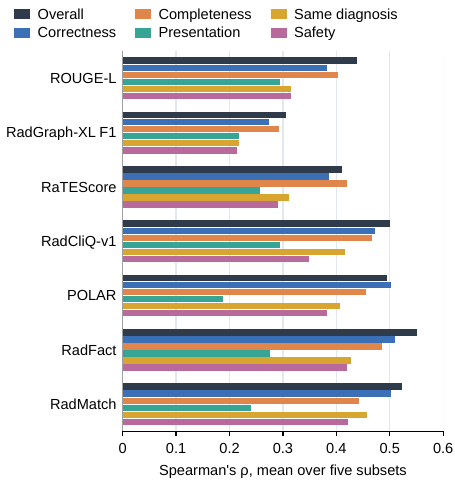}
  \caption{Spearman's $\rho$ between seven metrics and the reader mean of each question, averaged over the five subsets with 200 pairs. Safety is coded so that a higher value means no serious risk.}
  \label{fig:metricprofiles}
\end{figure}

Table~\ref{tab:questions} extends Table~\ref{tab:metrics} from the overall rating to all six questions, computed in the same way, and Figure~\ref{fig:metricprofiles} shows the means over five subsets for seven metrics.
The questions differ in how well the two readers agree (Table~\ref{tab:agreement}), which limits the correlation that a metric can reach, in particular for presentation in the chest X-ray and chest CT subsets.

\paragraph{CT-FineBench.}
CT-FineBench asks questions about the findings of the reference that fit its schema of chest findings, and its score is the mean over these questions.
For 30 of the 200 chest CT references the released question set is empty, so the score is undefined, as in the original work.
Of these, 19 are among the 22 references labeled normal (Table~\ref{tab:arms}), 4 others contain only negative statements and 7 report only findings outside the chest, such as hepatic steatosis or nephrolithiasis.
CT-FineBench thus scores only 3 of the 22 references labeled normal, which are easier for the other metrics, so we compare all metrics on the remaining 170 pairs.
On these pairs it correlates at 0.52 with the completeness rating, against 0.31 for the next metric, ROUGE-L, and at 0.20 to 0.24 with the overall rating, correctness and same diagnosis, where it lies in the middle of the other metrics.
On completeness, its difference to every other metric is significant (paired bootstrap, Holm correction), the smallest being 0.21 to ROUGE-L (95\% CI 0.04--0.38).

\subsection{RadGraph and RadGraph-XL}

RadGraph F1 and RadGraph-XL F1 differ only in the training data of the extractor, chest X-ray reports in the first case and reports from four modality--anatomy pairs in the second.
The broader training data do not lead to higher agreement, as RadGraph-XL F1 is lower in chest CT (0.10 against 0.20), head CT (0.56 against 0.66) and histopathology (0.31 against 0.40), equal in brain MRI (0.78) and slightly higher in chest X-ray (0.28 against 0.24) and ultrasound (0.06 against $-$0.01).
In a paired bootstrap test with Holm correction over the subsets, RadGraph-XL F1 is significantly lower in head CT \prelim{and in brain tumor MRI (0.29 against 0.42)}, and in no subset significantly higher.

\begin{table*}[t]
  \centering
  \footnotesize
  \setlength{\tabcolsep}{5pt}
  \renewcommand{\arraystretch}{0.94}
  \begin{tabular}{@{}lccccccc@{\hspace{10pt}}ccccccc@{}}
    \toprule
     & \multicolumn{7}{c@{\hspace{10pt}}}{\textbf{Overall}} & \multicolumn{7}{c@{}}{\textbf{Completeness}} \\
    \cmidrule(l{5pt}r{10pt}){2-8}\cmidrule{9-15}
    \textbf{Metric} & XR & CT & HCT & MRI & BT & US & Path. & XR & CT & HCT & MRI & BT & US & Path. \\
    \midrule
    BLEU & .21 & .27 & .66 & .79 & \prelim{.33} & \mns .04 & .35 & .22 & .23 & .70 & .68 & \prelim{.25} & .06 & .30 \\
    ROUGE-L & .43 & .43 & .52 & .82 & \prelim{.33} & .11 & .40 & .42 & .39 & .56 & .68 & \prelim{.34} & .12 & .41 \\
    BERTScore & .41 & .38 & .55 & .82 & \prelim{.35} & .23 & .43 & .48 & .34 & .68 & .72 & \prelim{.38} & .20 & .43 \\
    \addlinespace
    CheXbert F1 & .15 & .04 & \mns .06 & \mns .13 & \prelim{.07} & .02 & \textendash & .15 & \mns .07 & \mns .06 & \mns .15 & \prelim{.07} & .03 & \textendash \\
    RadGraph F1 & .24 & .20 & .66 & .78 & \prelim{.42} & \mns .01 & .40 & .25 & .19 & .71 & .69 & \prelim{.34} & .05 & .42 \\
    SRR-BERT & .31 & .33 & .13 & .37 & \prelim{.09} & .33 & .12 & .28 & .32 & .16 & .23 & \prelim{\mns .01} & .33 & .11 \\
    RadCliQ-v1 & .50 & .42 & .72 & .78 & \prelim{.37} & .41 & .39 & .50 & .34 & .72 & .67 & \prelim{.37} & .40 & .43 \\
    GREEN & .51 & .21 & .60 & .75 & \prelim{.27} & .16 & .53 & .44 & .08 & .70 & .63 & \prelim{.29} & .23 & .47 \\
    CRIMSON & .45 & .16 & .58 & .50 & \prelim{.18} & .42 & .21 & .34 & .14 & .58 & .38 & \prelim{.06} & .34 & .20 \\
    RadFact & .54 & .40 & .79 & .78 & \prelim{.40} & .58 & .45 & .47 & .28 & .87 & .74 & \prelim{.34} & .57 & .36 \\
    \addlinespace
    RaTEScore & .34 & .35 & .76 & .80 & \prelim{.40} & .16 & .41 & .38 & .36 & .80 & .72 & \prelim{.35} & .22 & .42 \\
    RadGraph-XL F1 & .28 & .10 & .56 & .78 & \prelim{.29} & .06 & .31 & .29 & .12 & .64 & .69 & \prelim{.22} & .07 & .29 \\
    POLAR & .58 & .39 & .78 & .68 & \prelim{.39} & .51 & .31 & .51 & .35 & .81 & .71 & \prelim{.27} & .44 & .27 \\
    RadMatch & .58 & .43 & .38 & .59 & \prelim{.20} & .51 & .50 & .43 & .30 & .45 & .57 & \prelim{.22} & .49 & .43 \\
    \addlinespace
    CT-FineBench & \no & .20 & \no & \no & \no & \no & \no & \no & .52 & \no & \no & \no & \no & \no \\
    HeadCT-ONE & \no & \no & .79 & \no & \no & \no & \no & \no & \no & .78 & \no & \no & \no & \no \\
    HARE & \no & \no & \no & \no & \no & \no & .37 & \no & \no & \no & \no & \no & \no & .34 \\
    \midrule
     & \multicolumn{7}{c@{\hspace{10pt}}}{\textbf{Correctness}} & \multicolumn{7}{c@{}}{\textbf{Same diagnosis}} \\
    \cmidrule(l{5pt}r{10pt}){2-8}\cmidrule{9-15}
    \textbf{Metric} & XR & CT & HCT & MRI & BT & US & Path. & XR & CT & HCT & MRI & BT & US & Path. \\
    \midrule
    BLEU & .17 & .25 & .61 & .64 & \prelim{.29} & \mns .05 & .32 & .18 & .20 & .55 & .55 & \prelim{.26} & \mns .07 & .33 \\
    ROUGE-L & .36 & .40 & .51 & .68 & \prelim{.24} & .09 & .38 & .28 & .33 & .42 & .55 & \prelim{.25} & \mns .06 & .48 \\
    BERTScore & .32 & .37 & .50 & .67 & \prelim{.30} & .25 & .45 & .27 & .33 & .45 & .58 & \prelim{.29} & .02 & .54 \\
    \addlinespace
    CheXbert F1 & .03 & .06 & \mns .05 & \mns .17 & \prelim{.09} & .04 & \textendash & .08 & .03 & .02 & \mns .10 & \prelim{.11} & \mns .06 & \textendash \\
    RadGraph F1 & .24 & .24 & .63 & .65 & \prelim{.42} & .00 & .40 & .15 & .19 & .57 & .57 & \prelim{.37} & \mns .13 & .50 \\
    SRR-BERT & .29 & .37 & .14 & .46 & \prelim{.16} & .34 & .12 & .27 & .28 & \mns .01 & .40 & \prelim{.17} & .21 & .20 \\
    RadCliQ-v1 & .45 & .44 & .70 & .65 & \prelim{.34} & .39 & .43 & .34 & .35 & .61 & .57 & \prelim{.33} & .33 & .50 \\
    GREEN & .45 & .24 & .56 & .67 & \prelim{.31} & .21 & .44 & .35 & .19 & .50 & .52 & \prelim{.26} & .06 & .53 \\
    CRIMSON & .44 & .21 & .60 & .57 & \prelim{.25} & .41 & .26 & .39 & .26 & .48 & .54 & \prelim{.21} & .35 & .25 \\
    RadFact & .48 & .39 & .79 & .73 & \prelim{.40} & .61 & .34 & .36 & .33 & .68 & .61 & \prelim{.36} & .43 & .41 \\
    \addlinespace
    RaTEScore & .30 & .37 & .72 & .69 & \prelim{.34} & .20 & .37 & .20 & .35 & .67 & .57 & \prelim{.30} & \mns .01 & .44 \\
    RadGraph-XL F1 & .26 & .08 & .56 & .64 & \prelim{.25} & .06 & .33 & .21 & .11 & .43 & .57 & \prelim{.21} & \mns .10 & .30 \\
    POLAR & .56 & .39 & .73 & .70 & \prelim{.46} & .53 & .34 & .38 & .33 & .60 & .60 & \prelim{.39} & .34 & .38 \\
    RadMatch & .48 & .45 & .37 & .63 & \prelim{.25} & .52 & .43 & .51 & .39 & .14 & .57 & \prelim{.21} & .38 & .44 \\
    \addlinespace
    CT-FineBench & \no & .23 & \no & \no & \no & \no & \no & \no & .24 & \no & \no & \no & \no & \no \\
    HeadCT-ONE & \no & \no & .78 & \no & \no & \no & \no & \no & \no & .69 & \no & \no & \no & \no \\
    HARE & \no & \no & \no & \no & \no & \no & .40 & \no & \no & \no & \no & \no & \no & .50 \\
    \midrule
     & \multicolumn{7}{c@{\hspace{10pt}}}{\textbf{Safety}} & \multicolumn{7}{c@{}}{\textbf{Presentation}} \\
    \cmidrule(l{5pt}r{10pt}){2-8}\cmidrule{9-15}
    \textbf{Metric} & XR & CT & HCT & MRI & BT & US & Path. & XR & CT & HCT & MRI & BT & US & Path. \\
    \midrule
    BLEU & .16 & .26 & .42 & .49 & \prelim{.21} & \mns .05 & .15 & .03 & .19 & .28 & .71 & \prelim{.20} & .06 & .29 \\
    ROUGE-L & .28 & .35 & .26 & .55 & \prelim{.19} & .10 & .30 & .10 & .20 & .38 & .76 & \prelim{.30} & .11 & .31 \\
    BERTScore & .27 & .35 & .38 & .53 & \prelim{.23} & .26 & .26 & .08 & .16 & .22 & .75 & \prelim{.31} & .19 & .38 \\
    \addlinespace
    CheXbert F1 & .02 & .03 & \mns .07 & \mns .21 & \prelim{.13} & \mns .02 & \textendash & \mns .05 & .05 & .00 & \mns .15 & \prelim{.05} & \mns .04 & \textendash \\
    RadGraph F1 & .17 & .20 & .37 & .52 & \prelim{.34} & .02 & .27 & .00 & .13 & .32 & .72 & \prelim{.17} & \mns .01 & .30 \\
    SRR-BERT & .29 & .23 & .18 & .45 & \prelim{.13} & .37 & .12 & \mns .01 & .13 & .45 & .20 & \prelim{.01} & .19 & .29 \\
    RadCliQ-v1 & .32 & .37 & .42 & .53 & \prelim{.28} & .29 & .24 & .05 & .23 & .42 & .68 & \prelim{.26} & .23 & .28 \\
    GREEN & .33 & .16 & .48 & .52 & \prelim{.24} & .23 & .42 & .09 & .09 & .40 & .67 & \prelim{.15} & .05 & .22 \\
    CRIMSON & .38 & .07 & .43 & .44 & \prelim{.19} & .39 & .20 & \mns .05 & .01 & .56 & .25 & \prelim{.04} & .25 & .08 \\
    RadFact & .37 & .33 & .55 & .57 & \prelim{.30} & .46 & .36 & .08 & .11 & .45 & .67 & \prelim{.21} & .38 & .13 \\
    \addlinespace
    RaTEScore & .17 & .34 & .46 & .52 & \prelim{.25} & .19 & .23 & .07 & .13 & .34 & .75 & \prelim{.28} & .09 & .25 \\
    RadGraph-XL F1 & .23 & .06 & .32 & .52 & \prelim{.20} & .05 & .21 & .04 & .07 & .35 & .73 & \prelim{.12} & \mns .02 & .25 \\
    POLAR & .36 & .27 & .56 & .51 & \prelim{.35} & .48 & .30 & \mns .01 & .09 & .35 & .53 & \prelim{.13} & .26 & .07 \\
    RadMatch & .44 & .35 & .44 & .53 & \prelim{.25} & .47 & .33 & .01 & .08 & .33 & .43 & \prelim{.13} & .34 & .34 \\
    \addlinespace
    CT-FineBench & \no & .05 & \no & \no & \no & \no & \no & \no & .02 & \no & \no & \no & \no & \no \\
    HeadCT-ONE & \no & \no & .48 & \no & \no & \no & \no & \no & \no & .46 & \no & \no & \no & \no \\
    HARE & \no & \no & \no & \no & \no & \no & .27 & \no & \no & \no & \no & \no & \no & .19 \\
    \bottomrule
  \end{tabular}
  \caption{Spearman's $\rho$ between each metric and the reader mean of each of the six questions, per subset, abbreviated as in Table~\ref{tab:arms}. The Overall block repeats Table~\ref{tab:metrics}. Same diagnosis and safety are yes/no questions, and safety is coded so that a higher value means no serious risk. CT-FineBench scores 170 of the 200 chest CT pairs.}
  \label{tab:questions}
\end{table*}

\end{document}